\documentclass[10pt]{article}
\usepackage[margin=1in]{geometry}
\usepackage{amsmath,amssymb,bm}
\usepackage{graphicx,booktabs,float,needspace}
\usepackage[hidelinks]{hyperref}
\usepackage{microtype}
\usepackage{algorithm}
\usepackage{algpseudocode}
\newcommand{\placeholder}[1]{\par\noindent\textit{[#1]}\par}
\title{SliceGaussian: A Two-Phase Gaussian Optimisation Framework for Slice-Based Volumetric Reconstruction in Electron Microscopy}
\author{Armin~Sheibanifard\textsuperscript{1}, Hongchuan~Yu\textsuperscript{1}, and Zongcai~Ruan\textsuperscript{2}\\[0.5em]
\small \textsuperscript{1}National Centre for Computer Animation,\\
\small Faculty of Media, Science and Technology,\\
\small Bournemouth University, Poole, United Kingdom\\[0.3em]
\small \textsuperscript{2}Key Laboratory of Child Development and Learning Science,\\
\small Southeast University, Nanjing, China\\[0.3em]
\small Armin Sheibanifard: \href{mailto:asheibanifard@bournemouth.ac.uk}{\texttt{asheibanifard@bournemouth.ac.uk}}\\
\small Hongchuan Yu: \href{mailto:hyu@bournemouth.ac.uk}{\texttt{hyu@bournemouth.ac.uk}}\\
\small Zongcai Ruan: \href{mailto:rzc.rcls@seu.edu.cn}{\texttt{rzc.rcls@seu.edu.cn}}}
\date{}
\begin{document}
\maketitle
\begin{abstract}
Gaussian representations can provide explicit, continuous models of volumetric data, but their reconstruction quality depends on where primitives are placed and how their capacity is oriented. We present SliceGaussian, a two-phase framework that estimates an initial anisotropic Gaussian population from multiscale volumetric frequency and 3D structure before optimisation. Directional scale-to-wavelength violations guide subdivision over each Gaussian's support; continuous parameters are then optimised with a fixed population within each cycle, with explicit re-estimation between cycles. On three serial-section electron-microscopy volumes from CREMI (Circuit Reconstruction from Electron Microscopy Images, a MICCAI 2016 challenge), SliceGaussian reaches 39.05, 37.29, and 39.64\,dB PSNR using 0.47--0.67 million Gaussians. At matched counts, it exceeds the strongest competing Gaussian baseline by 1.53--3.23\,dB. Component analyses show that structure-guided orientation and per-axis anisotropic subdivision account for most of the improvement, while frequency matching adds a further consistent gain. The complete method fits each CREMI volume in 145--147\,s in our setup. Tests on noisier volumes reveal an important limitation: noise can be mistaken for fine structure, prompting excess subdivision and reducing fidelity to the underlying signal. SliceGaussian therefore offers a content-guided Gaussian representation rather than a general-purpose volume compressor, and noise-aware population estimation remains an important direction for future work.
\end{abstract}
\noindent\textbf{Code:} \url{https://github.com/asheibanifard/SliceGaussian/}

\section{Introduction}
Volumetric images acquired in microscopy, computed tomography, and magnetic resonance imaging are commonly stored as dense voxel grids~\cite{peddie2022volumeem,bruylants2015wavelet}, whose storage and processing costs grow cubically with spatial resolution. At modern acquisition scales, these costs affect not only storage but also transmission, visualisation, and interactive analysis. Compact continuous representations, including neural fields~\cite{sitzmann2020siren,lu2021neurcomp,sheibanifard2025endtoend} and Gaussian primitives~\cite{kerbl2023gaussian,zha2024r2,kong2026gaussianpile}, offer an alternative. Among them, Gaussian representations are attractive because they provide explicit, spatially localised, anisotropic primitives that can be evaluated and optimised continuously.

However, the efficiency of a Gaussian representation depends critically on its population: how many Gaussians are used, where they are placed, and how their spatial scales and orientations are configured. Existing adaptive approaches typically initialise a population and refine it during training through gradient- or importance-driven splitting, cloning, and pruning~\cite{kerbl2023gaussian,ye2024absgs,fan2024lightgaussian,fang2024mini,mallick2024taming,kheradmand2024mcmc,kong2026gaussianpile}. This makes population estimation reactive: the optimiser must first expose regions where the representation lacks capacity, and subsequent structural changes can disturb a field that has already been partially optimised. These issues are particularly relevant to volumetric data, whose local structures can exhibit strong directional variations that are not fully characterised by image-space optimisation signals.

We argue that much of the required representational capacity can be estimated directly from the input volume before optimisation. Local frequency content indicates the spatial scales that must be resolved~\cite{lindeberg1994,knutsson1994}, while 3D structural information reveals the principal directions along which detail varies~\cite{forstner1987,bigun1991}. A Gaussian whose extent is too large relative to the local wavelength cannot adequately represent that detail; conversely, subdividing an already sufficiently fine Gaussian wastes primitives. These observations motivate a structure-guided strategy that determines not only where additional Gaussians are needed, but also along which directions they should be allocated.

We therefore propose \textbf{SliceGaussian}, a two-phase framework for compact, frequency-aware Gaussian representation of slice-based volumes. Its central design principle is to separate discrete Gaussian population estimation from continuous parameter optimisation. In \textbf{Phase I}, we analyse the volume using multiscale band-pass decomposition and 3D structure tensors in physical coordinates. We combine local frequency and directional structural information to estimate scale-to-wavelength violations along each candidate Gaussian's principal axes. These violations are aggregated over the Gaussian's spatial support and used to determine per-axis anisotropic subdivision. Consequently, the initial population, including its placement, orientation, scale, and density, is guided by the volumetric content rather than discovered solely through optimisation.

In \textbf{Phase II}, we optimise the continuous parameters of the estimated Gaussian population using differentiable slice-based reconstruction. The population remains fixed within each optimisation cycle, allowing the optimiser to refine Gaussian centres, scales, orientations, and amplitudes without simultaneous changes to the representation's discrete structure. If further capacity is required, we re-estimate the population between cycles using the optimised Gaussians and the same support-aware subdivision criterion. To limit reconstruction disturbance, child amplitudes are fitted by least squares to approximate the parent Gaussian profile. This separation provides an explicit and interpretable mechanism for allocating representational capacity while keeping continuous optimisation and discrete population updates under control.

We evaluate SliceGaussian on three serial-section electron microscopy volumes from CREMI (Circuit Reconstruction from Electron Microscopy Images, a MICCAI 2016 challenge)~\cite{cremi}, EPFL CA1 (the cornu ammonis 1 hippocampal-region dataset from \'{E}cole polytechnique f\'{e}d\'{e}rale de Lausanne)~\cite{lucchi2012mitochondria}, and SNEMI3D (3D Segmentation of Neurites in Electron Microscopy Images, an ISBI 2013 challenge)~\cite{kasthuri2015saturated}. On CREMI, SliceGaussian achieves 3D PSNR values of 39.05, 37.29, and 39.64 dB, respectively, using about half the Gaussians required by GaussianPile~\cite{kong2026gaussianpile} and 3D Gaussian Splatting (3DGS)~\cite{kerbl2023gaussian}. It also reaches GaussianPile's final reconstruction quality earlier in the optimisation, although its complete training run takes longer. Capacity-matched experiments further show that Phase-I populations outperform uniform-grid initialisation by 1.7--2.7 dB, with per-axis anisotropic subdivision accounting for most of the improvement. On the noisier EPFL CA1 and SNEMI3D volumes, SliceGaussian remains competitive but is not uniformly strongest, while controlled noise experiments show that noise can trigger unnecessary subdivision.

Our contributions are summarised as follows:
\begin{itemize}
  \item \textbf{A two-phase Gaussian optimisation framework} that estimates the population from volumetric content before continuous optimisation, keeps it fixed within each optimisation cycle, and updates it only through explicit re-estimation between cycles.
  \item \textbf{A frequency- and structure-aware population estimation method} that combines multiscale band-pass analysis and 3D structure tensors in physical coordinates to measure directional scale-to-wavelength violations and guide anisotropic subdivision.
  \item \textbf{A support-aware, field-preserving population refinement strategy} that aggregates directional violations over each Gaussian's spatial support and initialises child amplitudes by least-squares fitting to the parent profile.
  \item \textbf{An evaluation on CREMI, EPFL CA1, and SNEMI3D} against Gaussian and neural volume representations, including population-estimation ablations and capacity-matched controls that isolate the contribution of anisotropic subdivision.
\end{itemize}
\section{Related Work}
\subsection{Volumetric compression and continuous representations}
Lossless compression preserves every voxel and is effective for structured but not generally noisy volumes, while predictive and transform-based methods exploit spatial correlations with varying levels of fidelity~\cite{bruylants2015wavelet}. 3D wavelets and video coders use similarity across slices, but reconstruct a volume on a grid and require decoding or interpolation before continuous, oblique-plane access. Error-bounded scientific-data compressors such as ZFP and SZ provide pointwise guarantees or fixed-rate random access, yet a numerical error bound does not distinguish meaningful structure from acquisition noise~\cite{di2016sz,lindstrom2014zfp}. These methods are primarily grids or codecs, whereas the present work evaluates an explicit continuous field fitted to one volume.

Implicit neural representations map spatial coordinates to scalar values, for example in SIREN, NeurComp, and partitioned or grid-based volume representations~\cite{sitzmann2020siren,lu2021neurcomp,martel2021acorn,mueller2022instant}. SIREN and Fourier-feature approaches address spectral bias, but a global network must evaluate every layer for every point and often requires larger or slower architectures as detail increases. Partitioned networks assign capacity to rectangular blocks that are generally unrelated to local tissue or membrane orientation, while hash and sparse voxel grids rely on a fixed lattice. Capacity is therefore global or lattice-based, and a network weight does not expose where representational capacity is consumed or along which principal direction it is insufficient. SliceGaussian instead uses a finite set of explicit Gaussians whose centres, scales, orientations, and densities are derived from the volume.

\subsection{Gaussian population control}
3D Gaussian Splatting represents a scene by anisotropic primitives and controls the population through gradient-based cloning, splitting, and pruning~\cite{kerbl2023gaussian}. A positional-gradient criterion or its variants can make densification more sensitive to unresolved detail, but the criterion is computed for a partially fitted model and depends on the optimisation schedule, rendered views, and loss~\cite{ye2024absgs,rotabulo2024revising,wang2025steepgs}. Methods that impose a memory budget, relocate primitives, or prune and quantise a trained population similarly make the discrete population a consequence of training-time signals~\cite{mallick2024taming,kheradmand2024mcmc,fang2024mini,fan2024lightgaussian}. Frequency regularisation and anti-aliasing constraints can improve how large Gaussians interact with rendered detail~\cite{yu2024mipsplatting,zhang2024fregs}, but do not estimate a local population before the volume is fitted.

SAD-GS is closest to the proposed method~\cite{lyu2026sadgs}. It combines band-pass frequency estimates and structure tensors to compare Gaussian scale with local wavelength and to subdivide along violating directions. SliceGaussian adopts the use of multiscale band weighting and per-axis scale matching, but applies them to a 3D volume in physical coordinates rather than to projected 2D training images. It evaluates a Gaussian over its spatial support, aggregates violation ratios with a robust percentile, estimates the initial population before continuous optimisation, and allows independent subdivision along all three principal axes. These differences make Phase I a content-derived population estimator instead of a densification rule that operates after part of the model has been trained.

\subsection{Gaussian representations of volumetric fields}
Gaussian volume representations predate modern 3D Gaussian Splatting through splat-based volume rendering and fitted ellipsoidal basis functions~\cite{westover1990footprint,jang2006ellipsoidal}. Differentiable Gaussian fields have subsequently been applied to X-ray and tomographic reconstruction~\cite{cai2024radiative,zha2024r2}. In such systems, population placement may be initialised from reconstructed density or high-gradient regions, while the final number and directional resolution remain tied to the optimisation process. Gaussian methods developed for slice-based volume reconstruction, including GaussianPile~\cite{kong2026gaussianpile}, represent an input volume with 3D additive Gaussians and train or densify the population from reconstruction signals. Similar methods for known volumetric data have used slice gradients, sparse voxel hierarchies, or memory-bounded placement, but generally leave the count or the degree of anisotropy to subsequent optimisation~\cite{liang2025innergs,he2026emgauss}. SliceGaussian instead estimates placement, orientation, scale, and subdivision together before the population is fitted.

\subsection{Scale space, structure tensors, and local frequency}
Sampling theory connects representational spacing to the highest spatial frequency present, while local frequency estimation must account for the uncertainty between spatial localisation and spectral localisation~\cite{lindeberg1994,knutsson1994}. Gaussian scale spaces provide a scale-ordered description of smooth and fine detail~\cite{witkin1984,koenderink1984,lindeberg1998}. Phase I uses adjacent scales to form Difference-of-Gaussians bands, squares and locally averages each response to obtain band energy, and combines representative band frequencies with normalised spatial weights. The resulting scalar wavelength summarises local frequency content and is subsequently used in a directional matching stage.

The structure tensor describes the distribution of gradient energy across directions and yields principal directions through eigendecomposition~\cite{forstner1987,bigun1991}. It is therefore well suited to distinguishing flat, planar, and linear structures and to assigning Gaussian orientation independently of local contrast sign. Wavelet-level and scale-space tensor constructions have also combined frequency and orientation, including SAD-GS, but were not used to create a complete initial population for a 3D volume. Phase I combines scale-space band energy, 3D structure tensors, support-aware aggregation, and anisotropic subdivision; this combination determines where capacity is needed and how fine it should be along each principal axis before continuous parameter optimisation begins.
\section{Methodology}
\label{sec:methodology}
\subsection{Overview}
Two-phase framework aims at constructing compact, frequency-aware Gaussian representations of volumetric scalar data. The key idea is to estimate the Gaussian population from the volume's multiscale frequency content and local 3D structure, rather than relying solely on optimisation gradients to identify regions requiring additional primitives.

Phase I estimates the initial Gaussian population by combining multiscale frequency analysis with local structural information to determine primitive placement, orientation, scale, and density through directional scale-to-wavelength matching and anisotropic subdivision. Phase II optimises the continuous Gaussian parameters for volume reconstruction while keeping the population fixed within each optimisation cycle. Population changes occur only between cycles through explicit re-estimation, with no splitting or pruning during optimisation.

\subsection{Gaussian Volume Representation}\label{sec:representation}
Let $V:\Omega\rightarrow\mathbb{R}$ denote a scalar volume defined over a physical domain $\Omega\subset\mathbb{R}^3$. We represent the volume using $M$ anisotropic Gaussian primitives,
\[\Psi=\{G_i\}_{i=1}^M,\qquad G_i=(\mu_i,\Sigma_i,\alpha_i)\]
where $\mu_i\in\mathbb{R}^3$ is the Gaussian centre, $\Sigma_i\in\mathbb{R}^{3\times3}$ is a positive-definite covariance matrix, and $\alpha_i$ is its peak amplitude.

We parameterise each covariance using a rotation matrix and three principal-axis standard deviations,
\[\Sigma_i=R_i\operatorname{diag}(s_{i1}^2,s_{i2}^2,s_{i3}^2)R_i^T\]
where the columns of $R_i$ define the Gaussian's principal directions and $s_{ik}$ denotes its standard deviation along principal axis $k$.

The reconstructed scalar field is represented by an additive Gaussian sum:
\begin{equation}\label{eq:field}
\hat V(x)=\sum_{i=1}^M\alpha_i\exp\left\{-\frac12(x-\mu_i)^T\Sigma_i^{-1}(x-\mu_i)\right\}.
\end{equation}
This formulation directly represents the scalar intensity field. The Gaussian population and its initial parameters are estimated in Phase I and subsequently refined in Phase II.

\Needspace{0.34\textheight}
\subsection{Phase I: Frequency-Aware Population Estimation}\label{sec:phase1}
\begin{figure}[H]
\centering
\includegraphics[width=\linewidth]{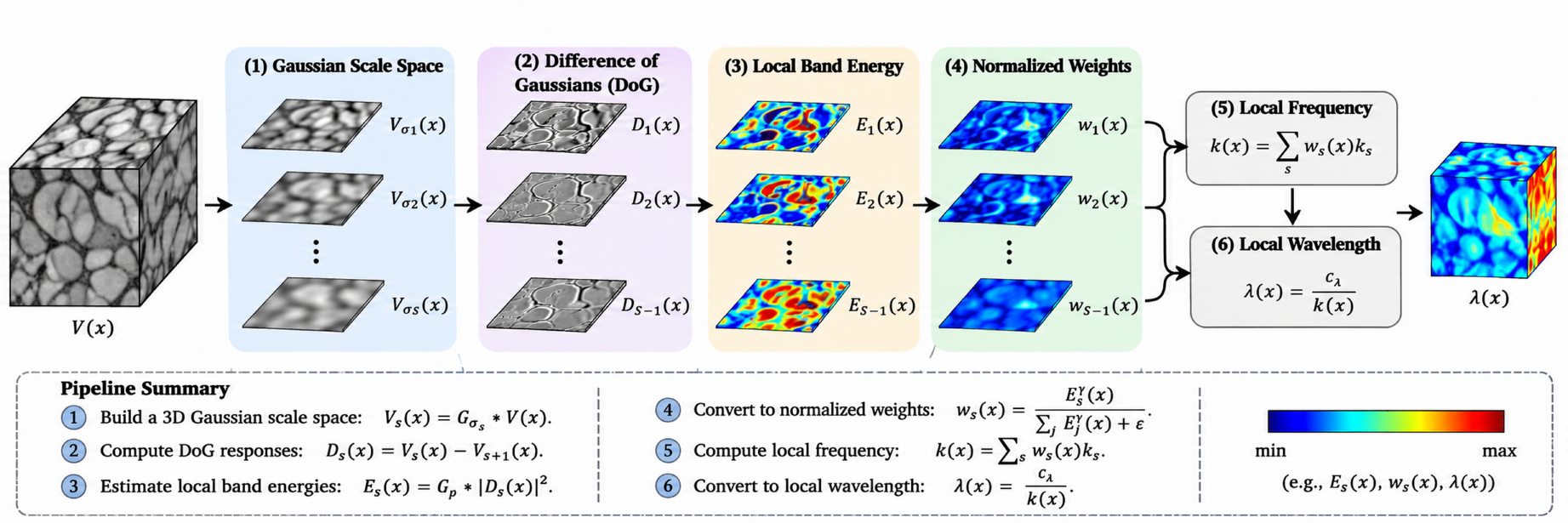}
\caption{Schematic of multiscale volumetric frequency analysis (Phase I, Eqs.~2--7). Gaussian scale-space construction produces $S$ smoothed volumes, from which $S-1$ DoG responses, local band energies and normalised weights are computed. The weighted characteristic frequency is subsequently converted to a scalar wavelength field. Intermediate planes and heatmaps are illustrative views of volumetric fields, not measured experimental results.}
\label{fig:multiscale_frequency}
\end{figure}
Phase I estimates an initial population of anisotropic Gaussians from the volumetric structure through six stages. The first three characterise local frequency content and structural orientation. The remaining stages transfer these properties to candidate Gaussians, evaluate directional scale violations over their spatial supports, and construct the initial population through anisotropic subdivision. Figure~\ref{fig:multiscale_frequency} illustrates the multiscale frequency analysis pipeline.

\subsubsection{Physical-Space Preprocessing}
We first normalise the input intensities and establish the physical coordinate system using voxel spacing $(h_x,h_y,h_z)$. All spatial operations, including Gaussian filtering, derivatives, covariance scales, and wavelength estimation, are expressed in consistent physical units.

For anisotropically sampled volumes, filtering and differentiation account for the physical spacing along each axis. Invalid or uninformative regions are excluded from local statistics, and boundary handling is defined to avoid artificial responses in the subsequent scale-space analysis.
\subsubsection{Multiscale Volumetric Frequency Analysis}
\begin{figure}[H]
\centering
\includegraphics[width=\linewidth]{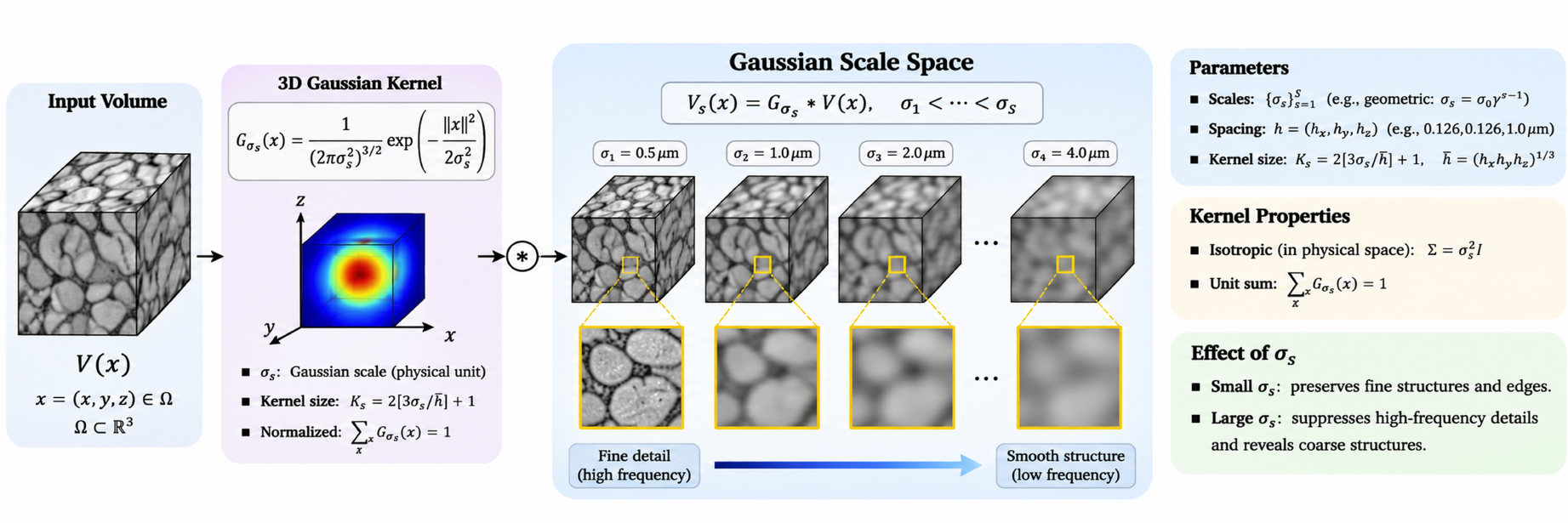}
\caption{Illustration of the multiscale Gaussian scale-space
construction. The input volume $V(x)$ is convolved with
3D Gaussian kernels $G_{\sigma_s}$ at progressively increasing
physical scales to generate smoothed volumes $V_s(x)$.
Smaller kernel scales preserve fine structural details,
whereas larger scales progressively suppress high-frequency
components and retain coarse volumetric structures.
The resulting scale-space representation provides the
foundation for subsequent frequency-band decomposition
and local wavelength estimation.}
\label{fig:gaussian_scale_space}
\end{figure}

\begin{figure}[H]
\centering
\includegraphics[width=\linewidth]{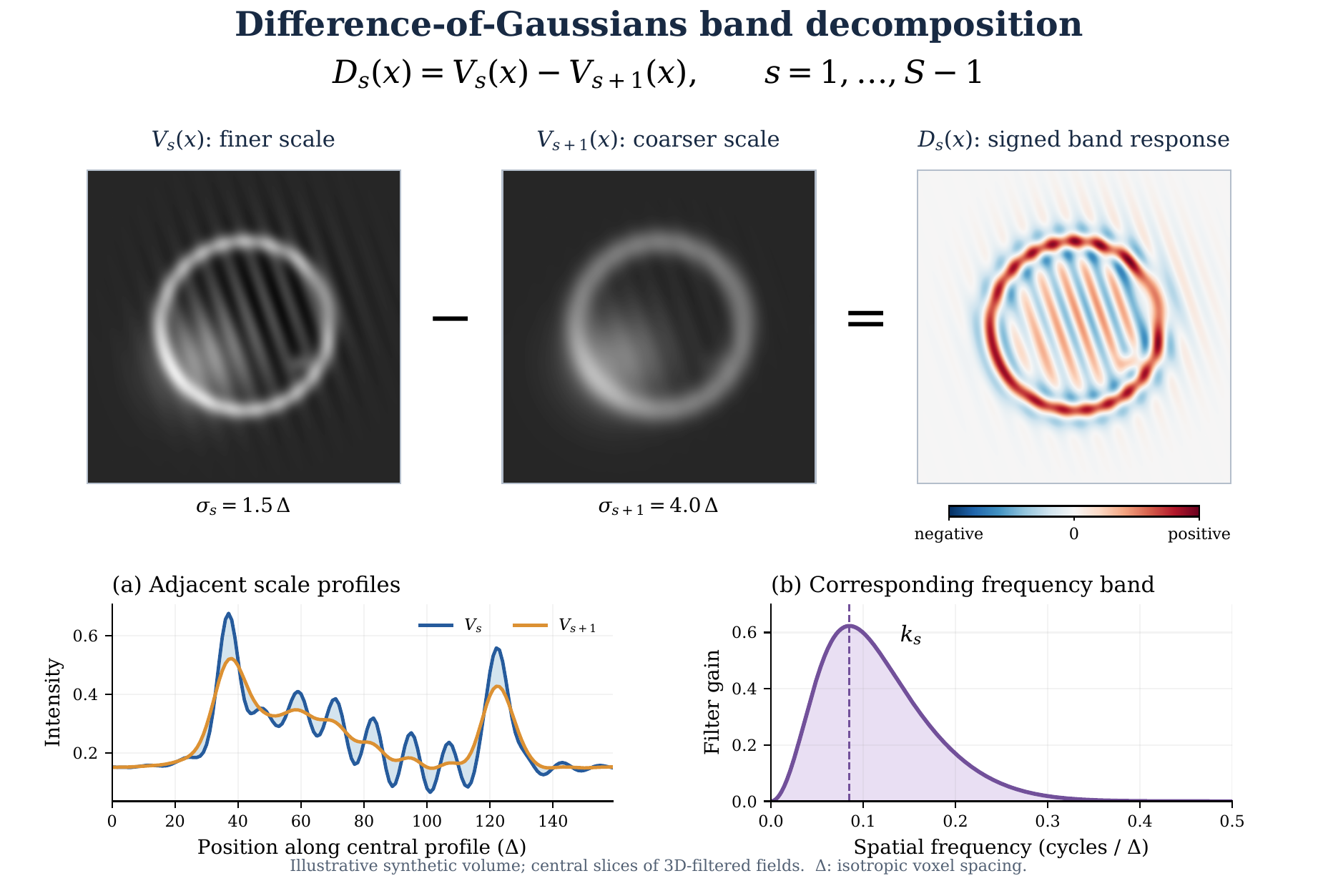}
\caption{Difference-of-Gaussians decomposition (Eq.~3). Adjacent Gaussian scale-space volumes are subtracted to obtain a signed band response. Central slices of an illustrative synthetic 3D volume show the finer and coarser scale levels and their difference. The lower panels compare central intensity profiles and show the corresponding filter gain, with its peak-response frequency $k_s$. Here, $\Delta$ denotes isotropic voxel spacing.}
\label{fig:dog_decomposition}
\end{figure}

To characterise volumetric detail at different spatial scales, we construct a 3D Gaussian scale space:
\begin{equation} V_s(x)=G_{\sigma_s}*V(x),\qquad \sigma_1<\cdots<\sigma_S.\end{equation}
where $G_{\sigma_s}$ is a 3D Gaussian kernel with physical scale $\sigma_s$.
Adjacent scale-space levels are differenced to obtain Difference-of-Gaussians (DoG) responses:
\begin{equation}D_s(x)=V_s(x)-V_{s+1}(x),\qquad s=1,\ldots,S-1.\end{equation}
Figure~\ref{fig:dog_decomposition} shows the DoG decomposition.
Each response captures signed intensity variations within a characteristic spatial-frequency band. To obtain a non-negative measure of local band strength, we square the response and average it over a spatial neighbourhood using a Gaussian integration kernel $G_\rho$. Although $G_\rho$ has the same Gaussian form as the earlier scale-space kernel $G_{\sigma_s}$, it serves a different purpose: $G_{\sigma_s}$ smooths the input volume to define the frequency bands, whereas $G_\rho$ smooths the squared DoG response to estimate local band energy. Its integration scale $\rho$ controls the spatial neighbourhood rather than the scale-space level $\sigma_s$. We therefore define the local band energy as
\begin{equation}E_s(x)=G_\rho*|D_s(x)|^2.\end{equation}
\begin{figure}[H]
\centering
\includegraphics[width=\linewidth]{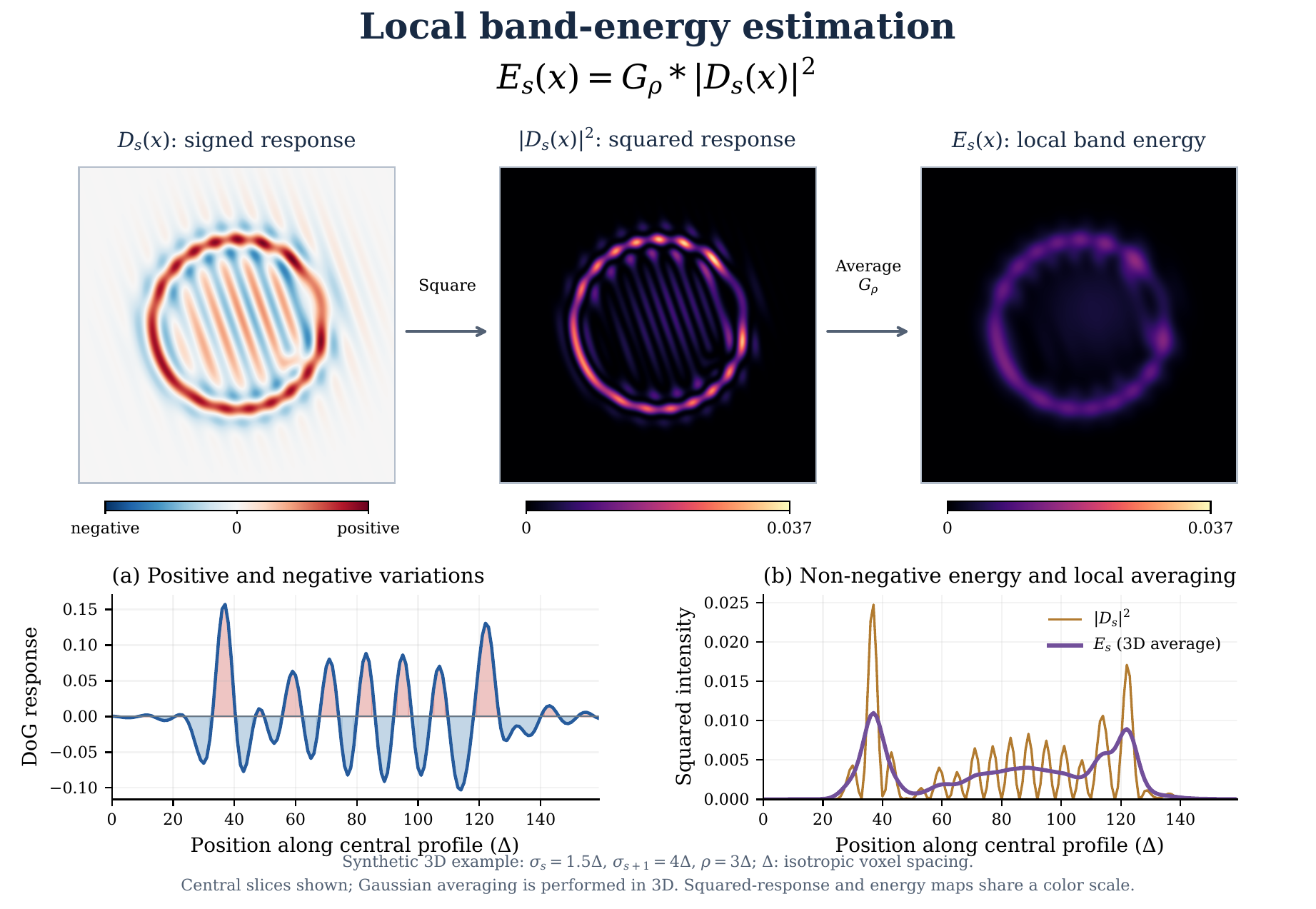}
\caption{Local band-energy estimation (Eq.~4). From left to right, central slices of an illustrative synthetic 3D volume show the signed DoG response $D_s$, its non-negative squared magnitude $|D_s|^2$, and the local energy $E_s$ obtained by normalised 3D Gaussian averaging. Squaring makes positive and negative responses contribute without sign cancellation; averaging distributes their contributions over the neighbourhood set by $\rho$. The lower panels show a central signed-response profile and compare the squared-response and energy profiles. The squared-response and energy maps share a colour scale. This example illustrates the computation rather than an experimental performance result.}
\label{fig:local_band_energy}
\end{figure}
Here, $\rho$ controls the spatial neighbourhood over which the band energy is aggregated.
Squaring the difference makes both positive and negative DoG responses contribute non-negative values, preventing opposite-signed variations from cancelling during Gaussian averaging. It also gives greater weight to stronger responses, so the resulting energy measures the local mean-square strength of intensity variations within the band rather than their sign.
Figure~\ref{fig:local_band_energy} illustrates this conversion from signed band responses to a spatially averaged, non-negative energy field. However, without normalisation, multiplying the volume intensities by a constant would increase the energies and therefore change the estimated frequency—even though the structures’ wavelengths remain unchanged. The local band energies are converted into normalised weights,
\begin{equation}\label{eq:frequency_weights}w_s(x)=\frac{E_s^\gamma(x)}{\sum_j E_j^\gamma(x)+\epsilon}.\end{equation}
where $j\in\{1,\ldots,S-1\}$ indexes all DoG frequency bands in the denominator, so the sum normalises the energy of band $s$ against the energies of all bands at the same location $x$. Here, $\gamma>0$ is a user-selected energy-weighting exponent that controls how strongly dominant frequency bands are emphasised, and $\epsilon>0$ provides numerical stability. Setting $\gamma=1$ gives weights proportional to the band energies, $\gamma>1$ concentrates the weights on stronger bands, and $0<\gamma<1$ distributes the weights more evenly among bands with non-zero energy. The exponent is a hyperparameter rather than a quantity derived from the local energies; its value can be selected using validation data to balance reconstruction accuracy and Gaussian population size. These weights express the relative contribution of each frequency band at each spatial location.

Each DoG band covers a range of spatial frequencies, potentially overlapping those of neighbouring bands. We represent band $s$ by a single characteristic frequency $k_s$, defined as the frequency at which its DoG filter has its maximum response. Thus, $k_s$ serves as a physically meaningful frequency label for the band, determined by the Gaussian kernel scales $\sigma_s$ and $\sigma_{s+1}$ rather than by the intensity variance of the filtered volume. It is fixed across spatial locations and does not denote the strongest frequency actually present near $x$. In contrast, $w_s(x)$ measures the relative local strength of the entire band, not the strength at exactly $k_s$. Combining these local strengths with the representative band frequencies gives
\begin{equation}k(x)=\sum_s w_s(x)k_s.\end{equation}
\begin{figure}[H]
\centering
\includegraphics[width=\linewidth]{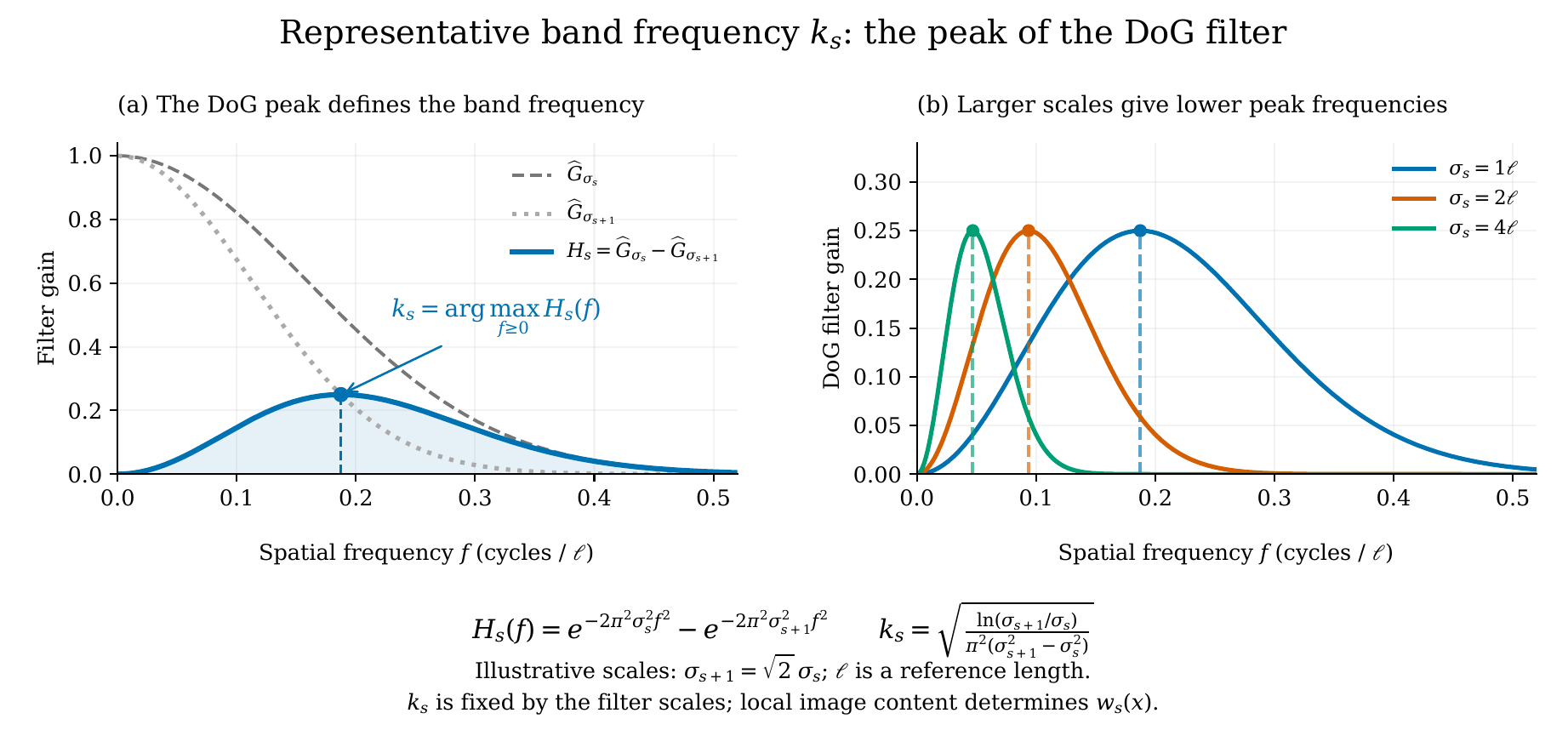}
\caption{Representative frequency $k_s$ of a DoG band. (a) The difference between the Fourier responses of two Gaussian kernels defines the band-pass gain $H_s(f)$; its maximum occurs at $k_s$. (b) Increasing both Gaussian scales shifts the peak towards lower spatial frequencies. Frequencies are expressed in cycles per reference length $\ell$, with illustrative adjacent scales satisfying $\sigma_{s+1}=\sqrt{2}\sigma_s$. The analytic peak formula applies to isotropic continuous Gaussian filters. The band frequency is fixed by the kernel scales, whereas the local weights $w_s(x)$ depend on the image content.}
\label{fig:local_characteristic_frequency}
\end{figure}
Figure~\ref{fig:local_characteristic_frequency} illustrates how the representative frequency $k_s$ is determined by the peak response of each DoG filter.
This weighted estimate summarises the local frequency content using one characteristic value; it need not coincide with an actual spectral peak. Where the total band energy is appreciable relative to $\epsilon$, the weights sum approximately to one and $k(x)$ is approximately a weighted average of the representative band frequencies.
To express the estimated frequency as a spatial length that can be compared with Gaussian widths, we convert it into a characteristic wavelength,
\begin{equation}\lambda(x)=\frac{c_\lambda}{k(x)}.\end{equation}
where $c_\lambda>0$ is a dimensionless calibration factor. When frequency is measured in cycles per unit length, the nominal conversion is $\lambda(x)=1/k(x)$, corresponding to $c_\lambda=1$. However, each DoG band contains a range of frequencies represented by a single peak-response frequency $k_s$. Their weighted combination can therefore differ from the true frequency of a local pattern. The factor $c_\lambda$ allows correction of an approximately consistent multiplicative bias in this estimate; it does not correct arbitrary frequency-dependent errors. Calibration can be performed using synthetic sinusoidal patterns with known wavelengths, which provide reference values before the estimator is applied to volumes with unknown local wavelengths. A non-unit factor is justified only if tests across the intended frequency range support a common correction; otherwise, $c_\lambda=1$ should be used.

The resulting wavelength field describes the local spatial scale of volumetric detail. Smaller wavelengths indicate rapidly varying structures requiring finer representation, whereas larger wavelengths correspond to smoother regions that can be represented using broader Gaussians. This stage estimates frequency content independently of structural orientation; directional information is incorporated in the following stage.

\subsubsection{Local 3D Structure and Orientation}
\begin{figure}[H]
\centering
\includegraphics[width=\linewidth]{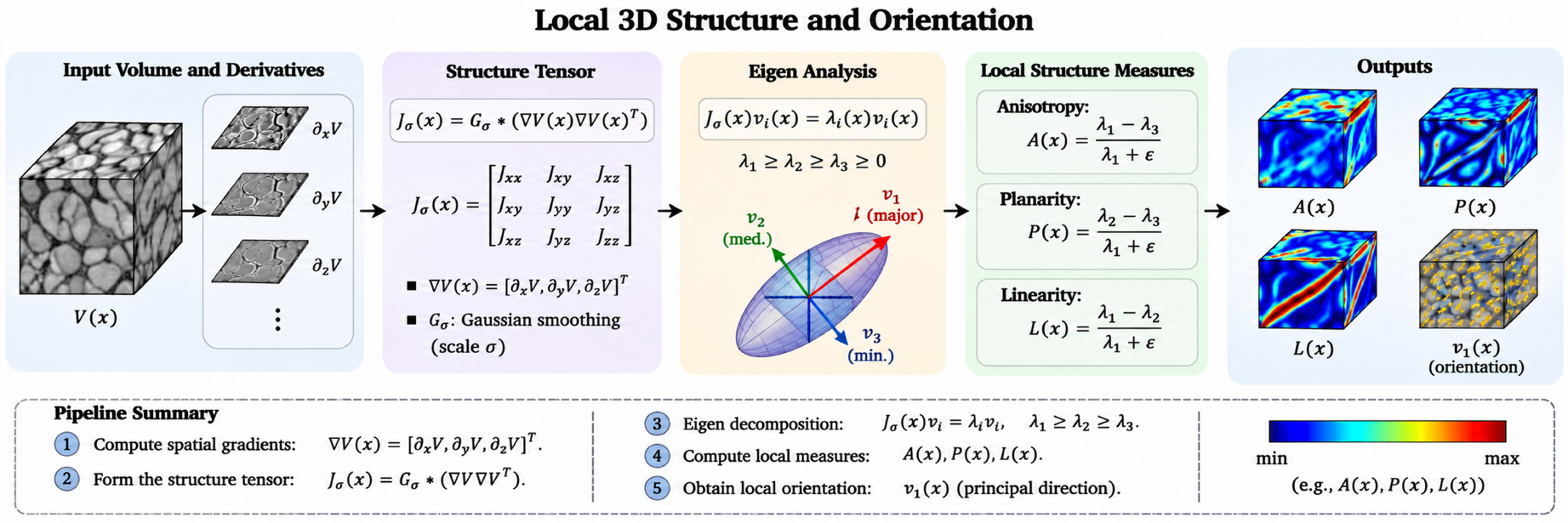}
\caption{Pipeline for local 3D structure and orientation estimation. Spatial derivatives of the input volume are combined into a Gaussian-integrated structure tensor. Eigendecomposition provides the principal directions and associated eigenvalues, from which local anisotropy, planarity and linearity can be described. The output views illustrate these structural measures and the principal orientation field. Volume views, tensor glyphs and output maps are schematic rather than experimental measurements.}
\label{fig:local_structure_orientation}
\end{figure}

While multiscale frequency analysis characterises the local spatial frequencies, it does not identify the directions in which the corresponding structures vary. We therefore use 3D structure tensors to estimate local structural orientation.
Figure~\ref{fig:local_structure_orientation} summarises the local structure and orientation estimation pipeline.

At each scale, the input to the structure-tensor calculation is the spatial gradient of the smoothed volume $V_s$. For a physical position $x=(x_1,x_2,x_3)^T$, this gradient is the column vector
\[
\nabla V_s(x)=\left(\frac{\partial V_s(x)}{\partial x_1},\frac{\partial V_s(x)}{\partial x_2},\frac{\partial V_s(x)}{\partial x_3}\right)^T.
\]
Its three components measure the local rates of intensity change along the physical coordinate axes. The gradient points in the direction of steepest intensity increase, and its magnitude quantifies the strength of that change. For sampled volumes, derivatives account for voxel spacing $(h_x,h_y,h_z)$, so the components are expressed in intensity per unit physical length. We form the outer product of this spacing-aware gradient and average it locally to construct the structure tensor:
\begin{equation}J_s(x)=G_\rho*\left(\nabla V_s(x)\nabla V_s^T(x)\right).\end{equation}
The structure tensor describes the local distribution of gradient energy (squared intensity change) across the three spatial directions. Its diagonal entries are Gaussian-weighted averages of the squared intensity derivatives, measuring the strength of change along each axis. Its off-diagonal entries are Gaussian-weighted averages of products of derivatives along different axes; they describe how these changes occur together and help capture structures tilted relative to the coordinate axes.

A stronger brightness difference produces larger gradients, even when the structure's orientation is unchanged. To reduce dependence on local contrast, we normalise each tensor by its trace,
\begin{equation}\hat J_s(x)=\frac{J_s(x)}{\operatorname{tr}(J_s(x))+\epsilon}.\end{equation}
The normalised tensors are aggregated across scales using the frequency weights from Eq.~\eqref{eq:frequency_weights}:
\begin{equation}J(x)=\sum_s w_s(x)\hat J_s(x).\end{equation}
We eigen-decompose the aggregated tensor,
\begin{equation}J(x)=R(x)\operatorname{diag}(\delta_1,\delta_2,\delta_3)R^T(x).\end{equation}
where the eigenvectors describe the principal directions of intensity variation and the eigenvalues quantify the corresponding directional gradient energy. For example, at a membrane, the eigenvector associated with the strongest intensity variation is typically oriented normal to the membrane surface.

The resulting tensor field provides the local structural orientation and directional information required for Gaussian population estimation.
\subsubsection{Gaussian-to-Volume Directional Matching}\label{sec:directional_matching}
\begin{figure}[H]
\centering
\includegraphics[width=\linewidth]{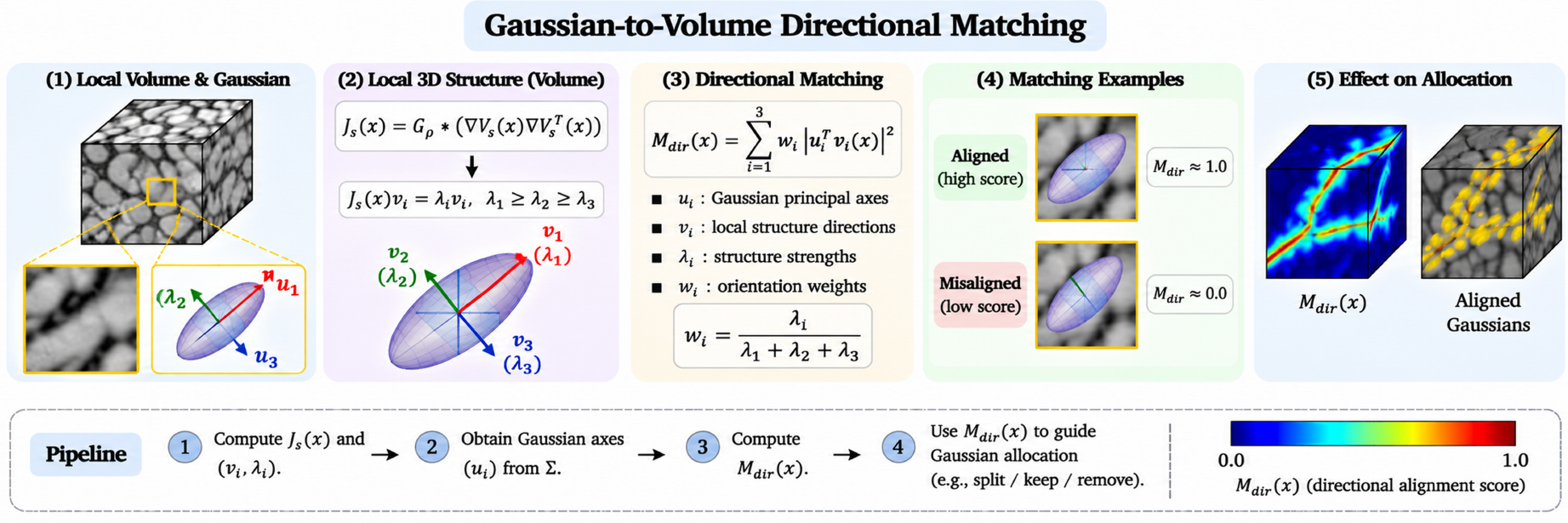}
\caption{Illustration of Gaussian-to-volume orientation matching. Local structure-tensor eigenvectors and eigenvalues describe the directions and relative strengths of intensity variation, which can be compared with Gaussian principal axes. The figure shows an illustrative orientation-alignment score $M_{\mathrm{dir}}$ and aligned and misaligned examples. This score is distinct from the directional frequency, wavelength and scale-violation ratio defined below, which also account for structural scale. The displayed weights are orientation weights used within the illustration, rather than the frequency-band weights $w_s(x)$. Volume views and allocation examples are schematic.}
\label{fig:directional_matching}
\end{figure}

Given the multiscale frequency and structural information, we determine how well each candidate Gaussian resolves the local volumetric structures along its principal axes.
Figure~\ref{fig:directional_matching} illustrates the comparison between Gaussian principal axes and local volumetric structure directions.

For a unit direction $u$, we estimate the local directional frequency by combining the multiscale band frequencies with their directional gradient-energy contributions,
\begin{equation}\label{eq:k}k^2(x,u)=\sum_s w_s(x)k_s^2u_s^T\operatorname{diag}(\delta_{s1},\delta_{s2},\delta_{s3})u_s.\end{equation}
Here, $\delta_{s1},\delta_{s2},\delta_{s3}$ are the eigenvalues of $\hat J_s(x)$, and $u_s=R_s^T(x)u$ expresses the unit direction $u$ in the corresponding eigenvector frame, whose basis vectors form the columns of $R_s(x)$. The quadratic form therefore measures the relative gradient energy associated with direction $u$ at scale $s$. The corresponding directional wavelength is,
\begin{equation}\lambda(x,u)=\frac{c_\lambda}{k(x,u)}.\end{equation}
For Gaussian $G_i$, let $u_{id}$ and $s_{id}$ denote its $d$-th principal direction and standard deviation, respectively. We measure the mismatch between its spatial extent and the local structural wavelength using the directional violation ratio,
\begin{equation}\label{eq:q}q_{id}(x)=\frac{s_{id}}{\lambda(x,u_{id})+\epsilon},\qquad d=1,2,3.\end{equation}
A large ratio indicates that the Gaussian is too broad relative to the local structural detail along that direction. A small ratio indicates that its current scale is sufficiently fine.
\subsubsection{Spatially Robust Support Aggregation}
Evaluating the directional violation only at a Gaussian's centre may overlook fine structures occurring elsewhere within its spatial support. We therefore aggregate the violation over the Gaussian's support region:
\begin{equation}\Omega_i=\{x:(x-\mu_i)^T\Sigma_i^{-1}(x-\mu_i)\le r^2\}.\end{equation}
For each principal axis, we evaluate the violation at valid support samples and compute the 90th percentile:
\begin{equation}P_{90}=\{q_{ik}(x):x\in\Omega_i;\ x\ \mathrm{valid}\}.\end{equation}
This support-aware aggregation captures substantial local scale violations without allowing isolated extreme responses to dominate the subdivision decision. It produces one robust violation estimate for each principal direction of every candidate Gaussian.
\subsubsection{Initial Frequency-Aware Anisotropic Densification}\label{sec:anisotropic_densification}
The aggregated violation estimates determine the subdivision count independently along each Gaussian principal axis:
\begin{equation}\label{eq:n}n_{id}=\max\left\{1,\min\left(n_{\max},\left\lceil\frac{\hat q_{id}}{\tau_q}\right\rceil\right)\right\},\qquad d=1,2,3.\end{equation}
where $\tau_q$ specifies the target ratio between Gaussian scale and local wavelength, and $n_{\max}$ limits the number of subdivisions per axis.

Unlike isotropic subdivision, this formulation allows each Gaussian to be refined independently along its three principal directions. Consequently, additional primitives are allocated primarily along directions where the current Gaussian scale is insufficient to represent local detail.

The resulting $n_{i1}n_{i2}n_{i3}$ children are arranged on a regular grid with $n_{id}$ positions along each principal axis $d$ in the parent Gaussian's local coordinate frame. Each child is identified by an index vector $j=(j_1,j_2,j_3)$, where $j_d\in\{0,\ldots,n_{id}-1\}$ specifies its zero-based grid position along axis $d$. For example, $j=(1,2,0)$ identifies the child at the second position along axis~1, the third position along axis~2, and the first position along axis~3, provided these positions exist in the grid. The centre of child $j$ is
\begin{equation}\mu_{ij}=\mu_i+R_i(t_1(j_1),t_2(j_2),t_3(j_3))^T.\end{equation}
where the displacement along principal axis $d$ is,
\begin{equation}t_d(j_d)=\left(\frac{j_d+0.5}{n_{id}}-0.5\right)2bs_{id}.\end{equation}
Here, $s_{id}$ denotes the parent Gaussian's standard deviation along its $d$-th principal axis, and $b$ controls the spatial extent of the child-centre grid relative to this standard deviation. The displacement $t_d(j_d)$ specifies the offset of child $j$ along the $d$-th principal axis of the parent Gaussian. The term $j_d+0.5$ places each child centre at the midpoint of its corresponding subdivision interval, while the subtraction of $0.5$ centres the normalised child positions symmetrically around the parent. The factor $2bs_{id}$ scales these normalised positions to physical displacements in the parent Gaussian's local coordinate frame. Consequently, the child centres are uniformly spaced along each principal axis, and their mean position coincides with the parent centre. Each child retains the parent's orientation, and its standard deviation along axis $d$ is set to $s_{id}/n_{id}$. Thus, the child distribution becomes finer along directions exhibiting stronger scale violations, while adequately resolved directions retain their original extent.

Child amplitudes are initialised by sampling the input volume at their centres and calibrating them using a global least-squares scale. The resulting initial population is denoted by,
\begin{equation}\Psi_0=\{G_i^{(0)}\}_{i=1}^{M_0}.\end{equation}
where $M_0$ is determined by the frequency-aware subdivision decisions. This population provides the initialisation for Phase II.
\subsection{Phase II: Fixed-Population Gaussian Optimisation}\label{sec:phase2}
Phase II optimises the continuous parameters of the initial Gaussian population estimated in Phase I. Let $\theta$ collect the trainable Gaussian centres, covariance scales, rotations, and amplitudes. The optimisation is performed with the population fixed:
\begin{equation}\theta^*=\arg\min_\theta\mathcal L(\theta;\Psi_0).\end{equation}
No splitting or pruning is performed within an optimisation cycle.

For slice-based reconstruction, each iteration samples a valid observed slice and renders the Gaussian representation on the corresponding acquisition plane. The rendered slice is compared with the measured slice using a combination of voxel fidelity, gradient consistency, multiscale consistency, and amplitude regularisation,
\begin{equation}\label{eq:loss}\mathcal L=\mathcal L_{\mathrm{vox}}+\beta_g\mathcal L_{\mathrm{grad}}+\beta_m\mathcal L_{\mathrm{multi}}+\beta_r\mathcal L_{\mathrm{reg}}.\end{equation}
where $\beta_g,\beta_m,\beta_r$ are balancing factors.

The voxel reconstruction term measures the absolute intensity difference between the observed and rendered slice pixels:
\[\mathcal L_{\mathrm{vox}}=\frac1K\sum_{m=1}^K|V(x_m)-\hat V(x_m)|\]
where $x_m$ denotes valid voxel sample $m$ and $K$ is the number of valid samples.

The gradient consistency term preserves local intensity transitions and boundaries:
\[\mathcal L_{\mathrm{grad}}=\frac1K\sum_{m=1}^K|\nabla V(x_m)-\nabla\hat V(x_m)|\]
Gradients are evaluated using physical in-plane spacing. Its contribution is controlled to avoid excessive fitting of noisy target gradients.

The multiscale consistency term compares smoothed target and rendered slices:
\[\mathcal L_{\mathrm{multi}}=\sum_s a_s\frac1K\sum_{m=1}^K|V_s(x_m)-\hat V_s(x_m)|\]
where $V_s$ and $\hat V_s$ denote the target and rendered slices smoothed at scale $s$, and $a_s$ weights the corresponding scale.

Finally, amplitude regularisation is defined as,
\[\mathcal L_{\mathrm{reg}}=\frac1M\sum_{i=1}^M|a_i|\]
This term discourages excessively large Gaussian amplitudes.

The continuous Gaussian parameters are updated using gradient-based optimisation while the population remains unchanged throughout the cycle.
\subsection{Population Re-estimation Between Optimisation Cycles}\label{sec:reestimation}
Although Phase II optimises a fixed Gaussian population, some Gaussians may remain too coarse to capture local structures. When no final Gaussian budget is specified, we use re-estimation between optimisation cycles to refine the population according to the user-selected violation threshold $\tau_q$. This threshold controls refinement; it does not identify an optimal population size. If a final budget is specified, Phase~I can instead be matched to that count and followed by fixed-population optimisation (Sec.~\ref{sec:reest}). After each cycle, we recompute directional violation ratios using the optimised Gaussian centres, orientations, and scales, then apply the support-aware aggregation and anisotropic subdivision procedures (Sections~\ref{sec:directional_matching}--\ref{sec:anisotropic_densification}). Gaussians exceeding the target threshold are subdivided along the corresponding principal axes. To preserve the reconstructed field, child amplitudes are fitted by least squares to approximate the parent Gaussian profile. Since the children retain the parent's principal axes, this fitting decomposes into independent one-dimensional problems along each axis. The resulting population initialises the next optimisation cycle. Thus, Gaussian parameters are optimised with a fixed population within each cycle, while population changes occur only through explicit re-estimation between cycles. Algorithm~\ref{alg:slicegaussian} summarises the complete procedure. The multiscale fields are computed once from the input volume and reused when the optimised population is re-estimated. Here, $C$ is the number of optimisation cycles and $T$ is the number of iterations per cycle.

\begin{algorithm}[htbp]
\caption{SliceGaussian: frequency-aware initialisation and cyclic optimisation}
\label{alg:slicegaussian}
\small
\begin{algorithmic}[1]
\Require Volume $V$, voxel spacing, valid-sample mask, scales $\{\sigma_s\}_{s=1}^{S}$,
\Statex \hspace{\algorithmicindent} subdivision parameters $\tau_q,n_{\max},b$, cycle count $C$, iterations $T$
\Ensure Optimised Gaussian population $\Psi$ representing $V$
\State Normalise $V$ and establish physical coordinates using voxel spacing
\State Compute $V_s=G_{\sigma_s}*V$ and $D_s=V_s-V_{s+1}$
\State Compute local energies $E_s$, weights $w_s$, and DoG peak frequencies $k_s$
\State Compute trace-normalised tensors $\hat J_s$ and the aggregated tensor $J$
\State Initialise a regular grid of candidate Gaussians oriented by eigenvectors of $J$
\State $\Psi\gets\Call{Subdivide}{\text{candidates}}$
\State Initialise child amplitudes from $V$ and calibrate their global least-squares scale
\For{$c=1,\ldots,C$}
    \State Initialise Adam and the learning-rate schedule for the current population
    \For{$t=1,\ldots,T$}
        \State Sample a valid observed slice and render $\hat V$ on its acquisition plane
        \State Evaluate $\mathcal L$ using Eq.~\eqref{eq:loss}
        \State Update centres, log-scales, rotations, and amplitudes using Adam
    \EndFor
    \If{$c<C$ and population re-estimation is enabled}
        \State $\Psi\gets\Call{Subdivide}{\Psi}$ using the optimised Gaussian parameters
        \State Fit new child amplitudes to their parent profiles by separable least squares
    \EndIf
\EndFor
\State \Return $\Psi$
\Statex
\Procedure{Subdivide}{$\mathcal P$}
    \State $\mathcal Q\gets\varnothing$
    \For{each Gaussian $G_i\in\mathcal P$}
        \State Sample valid points in the ellipsoidal support $\Omega_i$
        \For{$d=1,2,3$}
            \State Compute $q_{id}(x)=s_{id}/(\lambda(x,u_{id})+\epsilon)$ at support samples
            \State $\hat q_{id}\gets\operatorname{percentile}_{90}\{q_{id}(x):x\in\Omega_i,\ x\ \mathrm{valid}\}$
            \State $n_{id}\gets\max\{1,\min(n_{\max},\lceil\hat q_{id}/\tau_q\rceil)\}$
        \EndFor
        \State Retain $G_i$ if every $n_{id}=1$; otherwise replace it by the child grid
        \Statex \hspace{\algorithmicindent}\hspace{\algorithmicindent} defined in Section~\ref{sec:anisotropic_densification}, with scales $s_{id}/n_{id}$
        \State Add the retained Gaussian or its children to $\mathcal Q$
    \EndFor
    \State \Return $\mathcal Q$
\EndProcedure
\end{algorithmic}
\end{algorithm}

\section{Experimental Setup}
\label{sec:setup}
\subsection{Datasets}
We evaluate on five crops of electron microscopy volumes, which differ in tissue, instrument, voxel spacing and noise (Table~\ref{tab:datasets}). The settings of the method are the same on all of them.

\begin{table}[!htbp]
\centering
\caption{Datasets. Size: slices $\times$ rows $\times$ columns. Spacing: axial $\times$ in-plane $\times$ in-plane. Noise: standard deviation as a fraction of the intensity range, estimated from second differences along the rows (median absolute deviation).}
\label{tab:datasets}
\footnotesize
\resizebox{\textwidth}{!}{%
\begin{tabular}{@{}llllllc@{}}
\toprule
\textbf{Volume} & \textbf{Specimen} & \textbf{Imaging} & \textbf{Size (voxels)} & \textbf{Spacing (nm)} & \textbf{Axial / in-plane} & \textbf{Noise} \\
\midrule
CREMI A~\cite{cremi} & fruit fly brain & serial-section TEM & $125 \times 256 \times 256$ & $40 \times 4 \times 4$ & 10 & 0.010 \\
CREMI B~\cite{cremi} & fruit fly brain & serial-section TEM & $125 \times 256 \times 256$ & $40 \times 4 \times 4$ & 10 & 0.011 \\
CREMI C~\cite{cremi} & fruit fly brain & serial-section TEM & $125 \times 256 \times 256$ & $40 \times 4 \times 4$ & 10 & 0.010 \\
EPFL CA1~\cite{lucchi2012mitochondria} & mouse hippocampus & FIB-SEM & $125 \times 256 \times 256$ & $5 \times 5 \times 5$ & 1 & 0.050 \\
SNEMI3D~\cite{kasthuri2015saturated} & mouse cortex & ATUM-SEM & $100 \times 256 \times 256$ & $29 \times 6 \times 6$ & 4.8 & 0.021 \\
\bottomrule
\end{tabular}}
\end{table}

\subsubsection{CREMI}
The three CREMI volumes~\cite{cremi} are the main benchmark. Each crop contains all 125 slices and the central $256 \times 256$ pixels of the sample, and covers $5.0 \times 1.02 \times 1.02\,\mu$m. The spacing is ten times larger across the slices than within them, so structures that are well resolved in a slice can change markedly from one slice to the next. Slices 14 and 74 of CREMI C, counted from zero, are black. They are used neither for training SliceGaussian nor for scoring, and the scores of CREMI C are computed on the remaining 123 slices.

\subsubsection{EPFL CA1}
The EPFL volume~\cite{lucchi2012mitochondria} tests isotropic spacing and strong noise. We use the central crop of the training volume, which covers $0.63 \times 1.28 \times 1.28\,\mu$m. Its estimated noise is about five times that of CREMI~A, so that the score against the measured data also depends on how much of the noise a method reproduces.

\subsubsection{SNEMI3D}
The SNEMI3D volume~\cite{kasthuri2015saturated} has an anisotropy between those of CREMI and EPFL. We use all 100 slices and the central $256 \times 256$ pixels of the training volume, which cover $2.9 \times 1.54 \times 1.54\,\mu$m.

\subsubsection{CREMI A with added noise}
To test robustness to noise against a known reference, we add Gaussian noise with a standard deviation of 0.02 or 0.05 of the intensity range to CREMI~A, and clip the result to the range. The methods are fitted to the noisy volume and scored against the volume before the noise was added. That volume contains its own acquisition noise, so it is a reference for the added noise only.

\subsubsection{Preparation}
Apart from the added noise, the intensities of the crops are not changed: there is no denoising, contrast adjustment or registration. Every volume is scaled to $[0, 1]$ by its minimum and maximum. The whole volume is used for fitting and for scoring, as the task is to represent a given volume, and no slices are held out.
\subsection{Baselines and their adaptation}
\label{sec:baselines}
Our experimental goal is to compare continuous volumetric representation methods. We compare SliceGaussian with three Gaussian methods and three implicit neural representations. None of the Gaussian methods was run as published, because two of them expect photographs from many viewpoints and the third is our reimplementation of the published method. This subsection states what was kept and what was changed. The same settings are used on every volume unless stated otherwise. All methods receive the same normalised volume and are scored on the same slices, and each baseline is run with one seed. Unless stated otherwise, the Gaussian baselines are trained on the valid slices only.

\subsubsection{GaussianPile}
GaussianPile~\cite{kong2026gaussianpile} is the closest method in purpose. We use a reimplementation from the paper, with its initial population of $10^{6}$ random Gaussians, its loss ($L_1$ plus 0.2 times D-SSIM), 30,000 iterations, densification every 100 iterations from 500 to 25,000 with a gradient threshold of $5 \times 10^{-5}$, and pruning below an opacity of 0.02. The axial width of its focus model is set to $\sigma_z = 0$, which treats each slice as a plane of zero thickness and makes a rendered slice an additive sum that converts exactly to our representation. This is not the setting recommended by its authors, who set $\sigma_z$ to the slice spacing. We therefore also ran that setting on all five electron microscopy volumes with the same protocol. It was lower on every volume, by 4.3 / 6.4 / 6.5\,dB on CREMI A / B / C, 0.5\,dB on EPFL and 10.1\,dB on SNEMI3D, so we report $\sigma_z = 0$ as the better of the two on our data.

\subsubsection{3DGS}
Photographic 3DGS~\cite{kerbl2023gaussian} cannot be applied to slices directly. We follow the slice adaptation in~\cite{kong2026gaussianpile}. For a slice, the Gaussians whose centres are farther from its plane than three of their own axial standard deviations are masked out; the others are projected orthographically along the slice axis and alpha-composited. Each Gaussian has one grey value, initialised from the volume, instead of spherical harmonics. Initialisation, loss, learning rates, schedule and pruning are those of GaussianPile, including the absence of an opacity reset.

\subsubsection{SAD-GS}
SAD-GS~\cite{lyu2026sadgs} is adapted from its official code to the slice-adapted 3DGS above, with only the density control replaced.
\begin{itemize}
  \item \emph{Kept:} the multiscale structure tensor, the ratio of axis length to shortest local wavelength at a random point of each Gaussian, the votes over views, the split rule with $\lceil \sqrt{\eta_k} \rceil$ children along axis $k$, pruning, the opacity cap of 0.8, and densification every 500 iterations from 500 to 15,000. Here $\eta_k$ is the violation ratio of SAD-GS.
  \item \emph{Translated:} the structure tensor is computed on the volume instead of on images, and a view is a slice. Because a Gaussian is visible on few slices, the votes are accumulated in every iteration instead of every tenth. The gradient thresholds keep their ratio to the threshold of the base model; with the original absolute values the population exceeded five million Gaussians within 3,000 iterations.
  \item \emph{Removed:} the opacity reset. With one slice per iteration the opacities did not recover before the next densification, and pruning removed almost the whole population.
\end{itemize}
The default comparison uses a budget of $10^{6}$ Gaussians, filled by the splits with the largest violation first. We also report a run whose limit is $6 \times 10^{6}$, set by the memory of the GPU. This limit was reached on all three CREMI volumes, so the run shows the method at that limit and not at a count that it chose itself.

\subsubsection{Implicit neural representations}
NeurComp~\cite{lu2021neurcomp}, CoordNet~\cite{han2022coordnet} and INIF~\cite{dai2025inif} use the networks of their official code. They are trained on all voxels of the volume, including the black slices of CREMI C, and their predictions are scored like those of the other methods.
\begin{itemize}
  \item \emph{NeurComp:} a residual sinusoidal network with eight layers and the official training recipe. Its width is set from the ratio of voxels to parameters, 40, which gives 203,881 parameters on CREMI.
  \item \emph{CoordNet:} the official network with 1,486,148 parameters, trained for 50,000 steps.
  \item \emph{INIF:} the official network, sampler and learned optimiser, at a compression ratio of 16 relative to 8-bit data, trained for 40,000 steps. This gives 127,997 parameters on CREMI.
\end{itemize}
These networks have between 0.13 and 1.5 million parameters, whereas a Gaussian has eleven. The comparison is therefore between complete methods at their own sizes, and the size of each is reported with its score.

\subsection{Statistical protocol}
The complete SliceGaussian method on CREMI and the loss study are run with three seeds, and their means are reported; the standard deviation of the PSNR over seeds is at most 0.013\,dB. The baselines and the other analyses are run with one seed (seed 0). Differences of a few hundredths of a decibel between single runs are therefore not interpreted.

\subsection{Implementation and settings}
\label{sec:implementation}
The recorded SliceGaussian experiment environment uses a single NVIDIA RTX A4000 GPU, with 15.6\,GB of device memory reported by PyTorch, Python 3.11.16, and PyTorch 2.7.1 with CUDA 11.8 (\texttt{2.7.1+cu118}). The reference Linux build uses GCC 11 for the custom CUDA extension. Gaussian evaluation and differentiation are implemented with fused CUDA kernels, and the recorded numerical precision is 32-bit floating point.

Table~\ref{tab:settings} lists the settings used in all experiments unless stated otherwise; they were chosen once on CREMI and kept for every volume. Lengths are given in units of the smallest voxel spacing $h_{\min}$, so that the same settings apply to every volume; on CREMI, $h_{\min} = 4$\,nm.

\paragraph{Phase I: scales and frequency weights.}
The first four rows of the Phase~I block specify the multiscale analysis. Starting at $0.5\,h_{\min}$, successive Gaussian standard deviations are multiplied by $\sqrt{2}$ until $16\,h_{\min}$ is reached. This gives 11 smoothed levels and 10 adjacent DoG bands; on CREMI, the scales range from 2 to 64\,nm. Physical widths are divided by the voxel spacing along each axis before filtering, so anisotropic sampling does not turn a physically isotropic kernel into an isotropic voxel-space kernel. For band $s$, the integration width $\rho=2\sigma_{s+1}$ sets the neighbourhood over which squared band responses and gradient outer products are averaged. The exponent $\gamma=2$ squares the band energies before normalisation, increasing the relative contribution of stronger bands. The wavelength calibration $c_\lambda=1.078$ multiplies the reciprocal frequency; it compensates for the approximately 7\% wavelength underestimate observed for the filter bank on pure sinusoids. As defined in Sec.~\ref{sec:directional_matching}, the experiments use trace-normalised structure tensors of the smoothed volumes $V_s$ for directional frequency and candidate orientation; the DoG bands $D_s$ supply the local frequency weights.

\paragraph{Phase I: candidates and support statistics.}
Candidate centres form a regular grid with spacing $10\,h_{\min}$, and each candidate starts with three equal standard deviations of $5\,h_{\min}$. On CREMI these are 40\,nm and 20\,nm, respectively. The local structure tensor determines the candidate's principal axes. The support radius $r=2$ defines an ellipsoid extending two standard deviations along each principal axis; it is a dimensionless Mahalanobis radius rather than a physical distance. Each support is represented by 64 samples, including its centre, with the remaining samples drawn uniformly within the ellipsoid. Invalid samples are excluded. The directional violation ratios are evaluated at these samples, and their 90th percentile is computed separately for each principal axis. Thus, the percentile summarises spatial variation within a support, rather than variation across the three axes.

\paragraph{Phase I: subdivision.}
The threshold $\tau_q=0.1$ sets the target ratio of Gaussian standard deviation to local directional wavelength. The requested count along axis $k$ is $\lceil\hat q_{ik}/0.1\rceil$, bounded below by one and above by $n_{\max}=4$. Each parent therefore produces $n_{i1}n_{i2}n_{i3}$ children, at most 64, and axes that do not require refinement retain a count of one. The child-grid parameter $b=1$ places the child centres at the midpoints of equal subdivisions of the interval $[-s_{ik},s_{ik}]$ in the parent frame. Children inherit the parent's rotation, and their standard deviations become $s_{ik}/n_{ik}$. The upper bound of four limits the requested refinement; it does not guarantee that every child reaches the target ratio in one subdivision.

\paragraph{Phase II: sampling and loss.}
The first three rows of the Phase~II block specify the training observations and objective. One valid slice is rendered and compared with the measured slice per iteration. The voxel term has coefficient one, while the gradient, multiscale and amplitude-regularisation terms have coefficients $\beta_g=\beta_m=\beta_r=0.1$. For $L_{\mathrm{multi}}$, both the predicted and measured slices are Gaussian-smoothed in plane at standard deviations of 2 and 4 pixels. The two resulting discrepancies are averaged, corresponding to equal weights $a_s=1/2$; the smoothing widths are measured in pixels, unlike the physical-space widths of Phase~I.

\paragraph{Phase II: optimiser and learning rates.}
Adam updates four parameter groups separately. Their initial learning rates are $1.6\times10^{-5}E$ for centres, $10^{-3}$ for log-standard deviations, $2\times10^{-4}$ for rotation quaternions, and $2.5\times10^{-4}$ for peak amplitudes. Here, the scene extent is $E=1.1\sqrt{(Wh_x)^2+(Hh_y)^2+(Zh_z)^2}/2$, where $W,H,Z$ are the voxel counts along the three axes. Scaling the centre learning rate by $E$ makes position updates proportional to the physical size of the volume. Optimising log-scales preserves positive standard deviations, and normalised quaternions define rotations. Within each cycle of $T=10{,}000$ iterations, every group's learning rate follows $\eta(t)=\eta(0)\,0.1^{t/T}$, reaching one tenth of its initial value at the end of the cycle.

\paragraph{Phase II: numerical limits.}
The largest allowed ratio between a Gaussian's principal standard deviations is 1,000, which limits extreme anisotropy when evaluating its covariance in single precision. Rendering truncates Gaussian support at a radius of three standard deviations. A Gaussian whose peak contribution on the sampled slice has magnitude below $10^{-5}$ is skipped. These two cut-offs reduce rendering work; they are not pruning operations and do not remove the Gaussian from the population.

\paragraph{Cycles and child amplitudes.}
The default protocol uses threshold-driven re-estimation because no final Gaussian budget is prescribed. It evaluates population adaptation under a fixed refinement threshold, rather than fitting at a known target count. 
The final block specifies three optimisation cycles of 10,000 iterations each, for 30,000 iterations in total. The population is fixed within each cycle, and explicit re-estimation is performed between cycles. Newly created children receive amplitudes fitted by least squares to approximate their parent's Gaussian profile, rather than simply copying its amplitude. This transfer reduces the disturbance caused by replacing a parent, but is not an exact field-preserving decomposition. Each cycle starts a fresh Adam optimiser and its learning-rate schedule.

\begin{table}[!htbp]
\centering
\caption{Settings used in all experiments unless stated otherwise. $h_{\min}$: smallest voxel spacing.}
\label{tab:settings}
\footnotesize
\begin{tabular}{@{}ll@{}}
\toprule
\textbf{Setting} & \textbf{Value} \\
\midrule
\multicolumn{2}{@{}l}{\emph{Phase I}} \\
Scales $\sigma_s$ & $0.5$ to $16\,h_{\min}$, ratio $\sqrt{2}$ \\
Integration scale $\rho$ & $2\sigma_{s+1}$ \\
Weight exponent $\gamma$ & 2 \\
Calibration $c_\lambda$ & 1.078 \\
Candidate spacing & $10\,h_{\min}$ \\
Candidate standard deviation & $5\,h_{\min}$, isotropic \\
Support radius $r$, samples & 2, 64 \\
Percentile & 90 \\
Threshold $\tau_q$ & 0.1 \\
Largest count per axis $n_{\max}$ & 4 \\
Child-grid extent $b$ & 1 \\
\midrule
\multicolumn{2}{@{}l}{\emph{Phase II}} \\
Slices per iteration & 1 \\
$\beta_g,\ \beta_m,\ \beta_r$ & 0.1, 0.1, 0.1 \\
Smoothing in $L_{multi}$ & 2 and 4 pixels, equal weights $a_s$ \\
Optimiser & Adam \\
Learning rate, centres & $1.6 \times 10^{-5}\,\times$ scene extent \\
Learning rate, log-scales & $10^{-3}$ \\
Learning rate, rotations & $2 \times 10^{-4}$ \\
Learning rate, amplitudes & $2.5 \times 10^{-4}$ \\
Decay within a cycle & exponential, to $0.1\,\times$ \\
Largest scale ratio & 1,000 \\
Truncation & 3 standard deviations \\
Contributions skipped below & $10^{-5}$ \\
\midrule
\multicolumn{2}{@{}l}{\emph{Cycles}} \\
Cycles $\times$ iterations & $3 \times 10{,}000$ \\
Child amplitudes & least squares \\
\bottomrule
\end{tabular}
\end{table}

\section{Results}
\label{sec:results}
\subsection{Reconstruction fidelity on CREMI}
\label{sec:cremi}
\begin{table}[!htbp]
\centering
\caption{Comparison of complete methods on CREMI (A / B / C; C on its 123 valid slices), each at its own size. SliceGaussian: three cycles with re-estimation, mean of three seeds (standard deviation of the PSNR 0.003 / 0.006 / 0.012\,dB). Other methods: seed 0. SAD-GS is shown with a budget of $10^{6}$ Gaussians and at the limit of $6 \times 10^{6}$ set by the memory of the GPU, which it reached on all three volumes. GaussianPile uses $\sigma_z = 0$, the better of the two settings that we tested (Sec.~\ref{sec:baselines}). Size: Gaussians, or network parameters in brackets. Time: fitting time (Sec.~\ref{sec:setup}); for SliceGaussian, measured with the implementation of Sec.~\ref{sec:implementation} in three further runs per volume, which reproduce the scores in this row within 0.01\,dB. Bold: best of each column for each volume.}
\label{tab:cremi}
\footnotesize
\resizebox{\textwidth}{!}{%
\begin{tabular}{@{}lcccccc@{}}
\toprule
\textbf{Method} & \textbf{MAE $\downarrow$} & \textbf{RMSE $\downarrow$} & \textbf{SSIM $\uparrow$} & \textbf{PSNR (dB) $\uparrow$} & \textbf{Size} & \textbf{Time (s)} \\
\midrule
GaussianPile~\cite{kong2026gaussianpile} & 0.0192 / 0.0221 / 0.0209 & 0.0242 / 0.0278 / 0.0264 & 0.954 / 0.962 / 0.967 & 32.33 / 31.11 / 31.57 & 1,003,049 / 1,004,175 / 1,005,972 & 208 / 211 / 209 \\
3DGS~\cite{kerbl2023gaussian} & 0.0103 / 0.0114 / 0.0109 & 0.0134 / 0.0149 / 0.0146 & 0.985 / 0.988 / 0.989 & 37.43 / 36.53 / 36.72 & 1,017,892 / 1,023,425 / 1,025,329 & 311 / 312 / 313 \\
SAD-GS~\cite{lyu2026sadgs}, budget $10^{6}$ & 0.0100 / 0.0109 / 0.0105 & 0.0131 / 0.0144 / 0.0141 & 0.986 / 0.989 / 0.990 & 37.68 / 36.84 / 37.03 & 997,329 / 997,298 / 997,292 & 333 / 334 / 333 \\
SAD-GS~\cite{lyu2026sadgs}, limit $6 \times 10^{6}$ & 0.0090 / \textbf{0.0096} / 0.0093 & 0.0119 / \textbf{0.0128} / 0.0125 & \textbf{0.989} / \textbf{0.992} / 0.992 & 38.47 / \textbf{37.84} / 38.05 & 5,994,878 / 5,994,359 / 5,994,101 & 1,372 / 1,377 / 1,363 \\
NeurComp~\cite{lu2021neurcomp} & 0.0320 / 0.0407 / 0.0446 & 0.0411 / 0.0529 / 0.0575 & 0.836 / 0.829 / 0.794 & 27.72 / 25.52 / 24.80 & (203,881) & 381 / 380 / 380 \\
CoordNet~\cite{han2022coordnet} & 0.0134 / 0.0210 / 0.0208 & 0.0172 / 0.0279 / 0.0283 & 0.974 / 0.960 / 0.961 & 35.30 / 31.09 / 30.96 & (1,486,148) & 3,638 / 3,639 / 3,639 \\
INIF~\cite{dai2025inif} & 0.0291 / 0.0323 / 0.0368 & 0.0368 / 0.0409 / 0.0465 & 0.880 / 0.907 / 0.881 & 28.69 / 27.76 / 26.65 & (127,997) & 928 / 1,008 / 931 \\
SliceGaussian (ours) & \textbf{0.0083} / 0.0102 / \textbf{0.0077} & \textbf{0.0112} / 0.0137 / \textbf{0.0104} & 0.987 / 0.988 / \textbf{0.994} & \textbf{39.05} / 37.29 / \textbf{39.64} & 519,148 / 473,200 / 673,912 & \textbf{145} / \textbf{145} / \textbf{147} \\
\bottomrule
\end{tabular}}
\end{table}

\begin{figure}[!htbp]
\centering
\includegraphics[width=\textwidth]{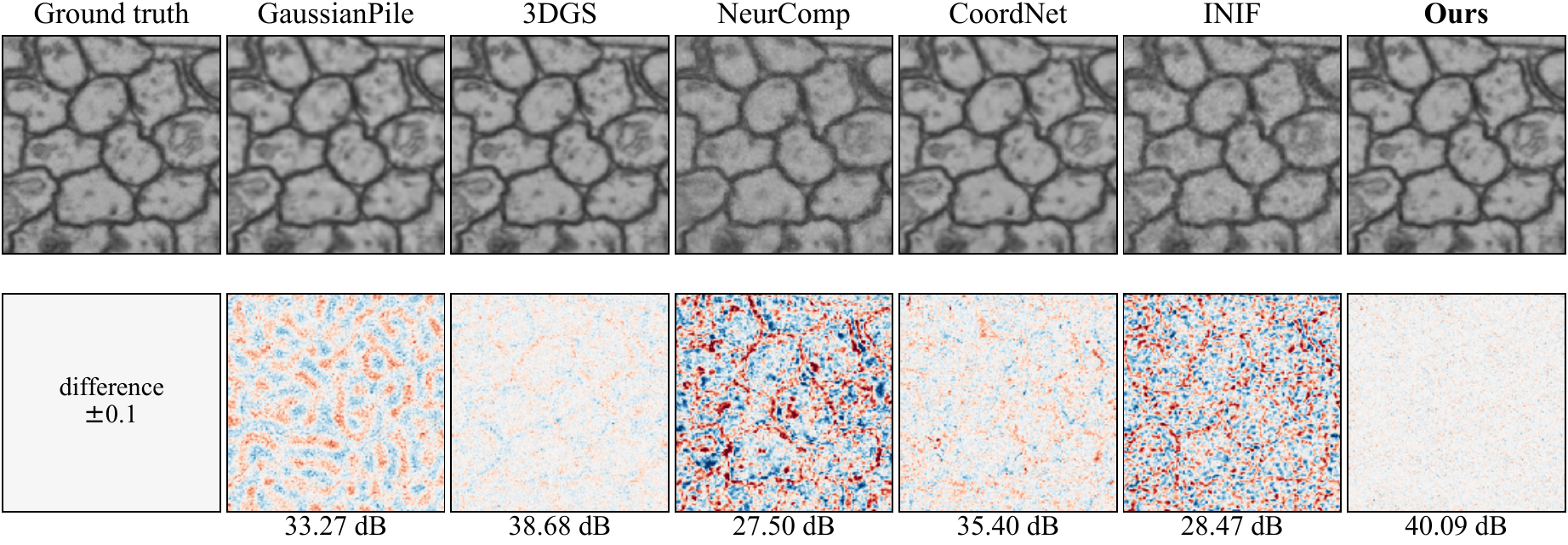}
\caption{Slice 62 of CREMI~A for the methods of Table~\ref{tab:cremi} except SAD-GS (seed 0). Top: reconstruction. Bottom: difference from the volume, shown from $-0.1$ to $0.1$. Values: PSNR of this slice; Table~\ref{tab:cremi} gives the scores of the volume.}
\label{fig:cremi_slices}
\end{figure}

Table~\ref{tab:cremi} compares the complete methods, each at the size that its own procedure produces. SliceGaussian reaches 39.05 / 37.29 / 39.64\,dB with 0.47--0.67 million Gaussians. With a similar budget of about one million Gaussians, the closest Gaussian methods reach 37.43--37.68\,dB on CREMI~A, 36.53--36.84\,dB on B and 36.72--37.03\,dB on C, so SliceGaussian is higher by 1.37 / 0.45 / 2.61\,dB with about half their Gaussians. The variation over seeds is small, at most 0.012\,dB in PSNR. To examine the effect of a larger population, SAD-GS was also allowed to grow until it reached the limit of six million Gaussians that the memory of our GPU allows. With twelve times as many Gaussians as SliceGaussian, it is higher on CREMI~B, by 0.55\,dB in PSNR, and has a higher SSIM on A and B. On A and C it remains 0.58 and 1.59\,dB lower in PSNR. Its fitting time at this size is about four times ours. The comparison therefore does not show that SliceGaussian is more accurate than every method at any size. At the same number of Gaussians, however, it is more accurate than all three on every CREMI volume (Sec.~\ref{sec:capacity}). Among the remaining Gaussian comparisons, GaussianPile is 6.2--8.1\,dB below SliceGaussian. It is also 5.1--5.4\,dB below the slice-adapted 3DGS, which shares its initialisation, loss and densification, and differs mainly in the renderer. In contrast, the neural representations are smaller, with 0.13--1.5 million parameters against 5.2--7.4 million for SliceGaussian at eleven numbers per Gaussian, but they are much less accurate. The best of them, CoordNet, reaches 35.30 / 31.09 / 30.96\,dB after about an hour of training. NeurComp and INIF, with the fewest parameters, remain below 29\,dB. The qualitative comparison in Fig.~\ref{fig:cremi_slices} complements these scores by showing where the errors lie on one slice: the residual of GaussianPile is blotchy, that of 3DGS follows the membranes, and those of the neural representations are structured, whereas the residual of SliceGaussian is spread more evenly over the slice. SliceGaussian is also the fastest of the Gaussian methods in this comparison. A complete run, with three cycles and two re-estimations, takes 145--147\,s, against 208--211\,s for GaussianPile and 311--334\,s for 3DGS and SAD-GS with a budget. Sec.~\ref{sec:time} examines the time needed to reach a given quality.

\subsection{Fidelity and capacity}
\label{sec:capacity}
\begin{figure}[!htbp]
\centering
\includegraphics[width=\textwidth]{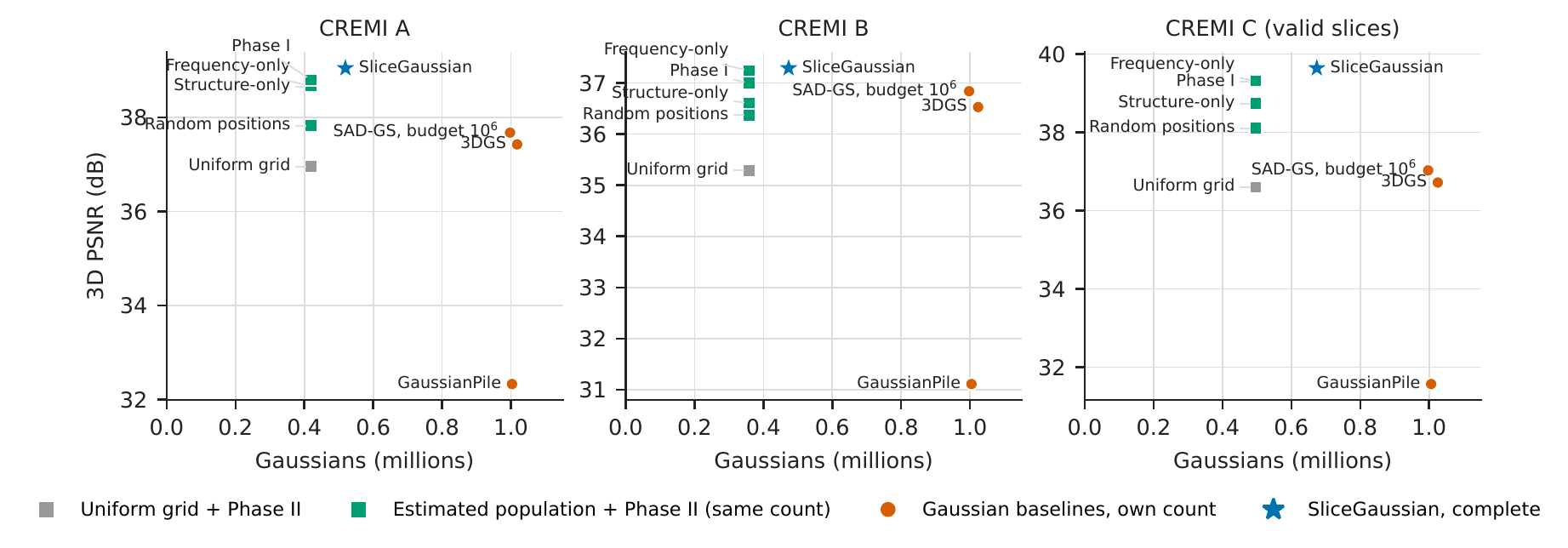}
\caption{PSNR against the number of Gaussians on CREMI. Squares: one Phase~II (30,000 iterations, no re-estimation) on populations of different estimators, all with the count of the default Phase~I (Sec.~\ref{sec:estimators}). Circles: the Gaussian baselines at their own counts. Star: the complete SliceGaussian (Table~\ref{tab:cremi}).}
\label{fig:fidelity_count}
\end{figure}

SliceGaussian reaches its fidelity with about half the Gaussians of the other Gaussian methods in Table~\ref{tab:cremi}. To remove count from the comparison, we retrained GaussianPile, 3DGS and SAD-GS with the count of the complete SliceGaussian on each volume, its mean final count over three seeds. Each starts from that many random Gaussians and is capped at it during densification; everything else is as in Table~\ref{tab:cremi}, with $\sigma_z = 0$ for GaussianPile and the budget of SAD-GS filled by the splits with the largest violation first (seed 0). Table~\ref{tab:matched} reports the resulting scores: at the same count, SliceGaussian is 2.09 / 1.53 / 3.23\,dB above SAD-GS, the best of the other Gaussian representations, 2.51 / 1.90 / 3.57\,dB above 3DGS and 5.49 / 4.75 / 7.54\,dB above GaussianPile, with the lowest MAE on every volume. Halving the count costs 3DGS 0.65--1.14\,dB and SAD-GS 0.62--1.08\,dB relative to their runs with about $10^{6}$ Gaussians, so the gap at equal count is larger than at their own counts. At this count the fitting times are similar for SliceGaussian and GaussianPile, 145--147\,s and 147--169\,s, and longer for 3DGS and SAD-GS, 194--263\,s. The population-estimation analysis further indicates that count alone does not explain the difference: the populations of Sec.~\ref{sec:estimators} with the count of the default Phase~I, 0.36--0.50 million Gaussians and thus fewer than the complete method, show the same pattern: after one Phase~II, the frequency-only population ends 0.71--2.60\,dB above 3DGS with about $10^{6}$ Gaussians, whereas the uniform grid at the same count ends 1.71--2.72\,dB below the frequency-only population. The way the Gaussians are placed and shaped, not their number, sets the fidelity (Fig.~\ref{fig:fidelity_count}).

\begin{table}[!htbp]
\centering
\caption{Gaussian representations at equal count (CREMI A / B / C; C on its valid slices). The baselines start from, and are capped at, the mean final count of the complete SliceGaussian (seed 0). SliceGaussian: complete method, mean of three seeds (Table~\ref{tab:cremi}). Time: fitting time, excluding evaluation; for SliceGaussian, measured as in Table~\ref{tab:cremi}. Bold: best of each column for each volume.}
\label{tab:matched}
\footnotesize
\resizebox{\textwidth}{!}{%
\begin{tabular}{@{}lccccc@{}}
\toprule
\textbf{Method} & \textbf{PSNR (dB) $\uparrow$} & \textbf{SSIM $\uparrow$} & \textbf{MAE $\downarrow$} & \textbf{Gaussians} & \textbf{Time (s)} \\
\midrule
GaussianPile~\cite{kong2026gaussianpile} & 33.56 / 32.54 / 32.10 & 0.966 / 0.973 / 0.971 & 0.0166 / 0.0186 / 0.0196 & 519,148 / 473,200 / 673,912 & 149 / \textbf{147} / 169 \\
3DGS~\cite{kerbl2023gaussian} & 36.54 / 35.39 / 36.07 & 0.983 / 0.986 / 0.988 & 0.0112 / 0.0127 / 0.0117 & 519,148 / 473,200 / 673,912 & 204 / 194 / 237 \\
SAD-GS~\cite{lyu2026sadgs} & 36.96 / 35.76 / 36.41 & 0.984 / 0.987 / 0.989 & 0.0108 / 0.0122 / 0.0111 & 517,251 / 471,370 / 671,758 & 232 / 222 / 263 \\
SliceGaussian (ours) & \textbf{39.05} / \textbf{37.29} / \textbf{39.64} & \textbf{0.987} / \textbf{0.988} / \textbf{0.994} & \textbf{0.0083} / \textbf{0.0102} / \textbf{0.0077} & 519,148 / 473,200 / 673,912 & \textbf{145} / \textbf{145} / \textbf{147} \\
\bottomrule
\end{tabular}}
\end{table}

\subsection{Time to quality}
\label{sec:time}
\begin{figure}[!htbp]
\centering
\includegraphics[width=\textwidth]{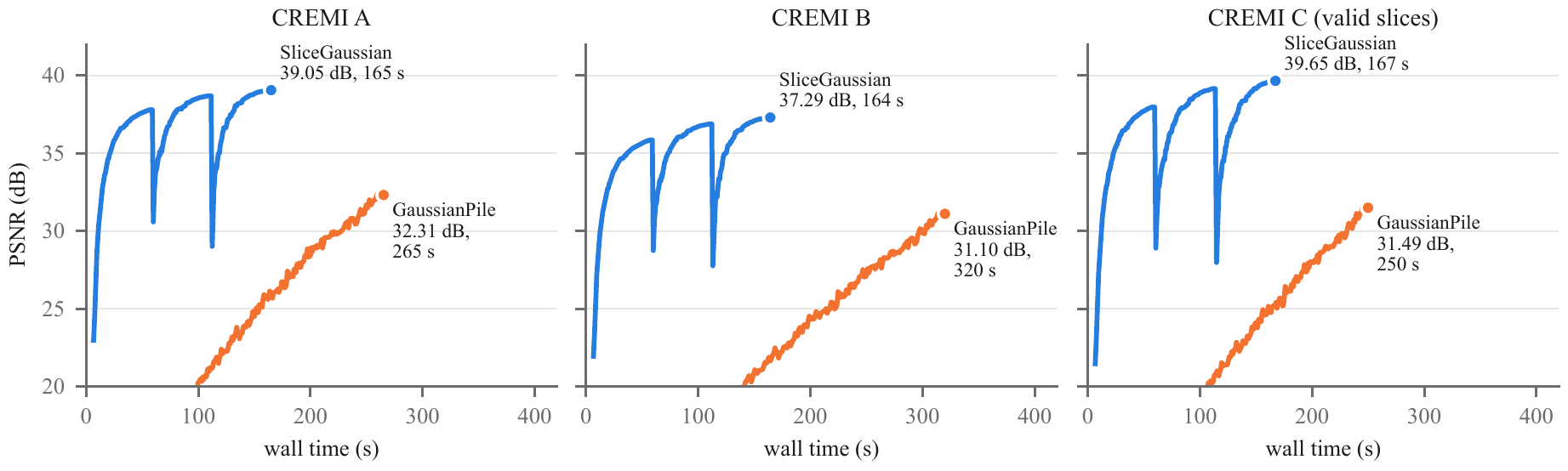}
\caption{PSNR against wall time on CREMI (seed 0), each method in a new process. The clock starts before the first import and includes loading, setup, the evaluations every 100 iterations and, for SliceGaussian, the two re-estimations, which cause the two drops. Dots: end of the complete run.}
\label{fig:time_quality}
\end{figure}

The duration of a complete run, compared in Sec.~\ref{sec:cremi}, is fixed by the number of iterations. A user who needs a given quality is better served by the time needed to reach it. We measure it for SliceGaussian and GaussianPile in a new process for each run, with the clock started before the first import, so that loading, setup, the evaluations and the re-estimations are included (Fig.~\ref{fig:time_quality}). Both methods are evaluated every 100 iterations, with the same code for the PSNR, and the time of the first evaluation at or above a threshold is reported without interpolation (Table~\ref{tab:time_quality}). Under this protocol, SliceGaussian reaches 28--30\,dB in 10--13\,s, whereas GaussianPile needs 194--298\,s. GaussianPile reaches 32\,dB only on CREMI~A, after 257\,s; SliceGaussian reaches it in 14--17\,s on all three volumes, and 36\,dB in 26--82\,s. The highest quality that GaussianPile attains on each volume, 31.17--32.39\,dB, is reached by SliceGaussian 17--21 times sooner, after 14--15\,s instead of 246--314\,s. Part of this difference comes from the start: Phase~I gives a population that scores 21.5--23.0\,dB before any optimisation, while GaussianPile starts from random Gaussians and passes 20\,dB only after 100--142\,s. However, the re-estimations lower the PSNR temporarily (Fig.~\ref{fig:time_quality}): the split itself costs 4.4--7.3\,dB, because the children replace their parents before they have been optimised (Sec.~\ref{sec:reest}), and the first 100 updates after the restart of the optimiser lower it further, to 7.1--9.7\,dB below the level before the split. The cycle that follows regains the previous level after 20--34\,s and ends higher than the previous one. A threshold may therefore be crossed, lost and crossed again; Table~\ref{tab:time_quality} gives the first crossing. For 3DGS and SAD-GS we have only the final PSNR and the fitting time, as they were evaluated every 5,000 iterations. Measured in fitting time, SliceGaussian reaches their final PSNR after 26--80\,s for 3DGS and 29--92\,s for SAD-GS with a budget of $10^{6}$ Gaussians, whereas their complete runs take 311--334\,s. This comparison is less precise than the one with GaussianPile: it sets our time to reach their final value against their time to finish, which favours SliceGaussian if they reach that value before the end. SAD-GS at the limit of six million Gaussians ends higher than SliceGaussian on CREMI~B, and that quality is therefore not reached.

\begin{table}[!htbp]
\centering
\caption{First wall time (s) at which the PSNR reaches a threshold, SliceGaussian / GaussianPile (CREMI, seed 0, as in Fig.~\ref{fig:time_quality}). NR: not reached in the complete run.}
\label{tab:time_quality}
\footnotesize
\begin{tabular}{@{}cccc@{}}
\toprule
\textbf{PSNR (dB)} & \textbf{CREMI A} & \textbf{CREMI B} & \textbf{CREMI C} \\
\midrule
28 & 9.6 / 193.9 & 10.5 / 262.2 & 10.6 / 198.9 \\
30 & 11.1 / 227.6 & 12.9 / 297.8 & 12.1 / 231.2 \\
32 & 13.6 / 257.1 & 17.3 / NR & 14.6 / NR \\
34 & 18.0 / NR & 26.1 / NR & 20.1 / NR \\
36 & 26.3 / NR & 82.3 / NR & 28.5 / NR \\
38 & 87.0 / NR & NR / NR & 87.2 / NR \\
\bottomrule
\end{tabular}
\end{table}

\subsection{Rate--distortion}
\label{sec:rd}
\begin{figure}[!htbp]
\centering
\includegraphics[width=\textwidth]{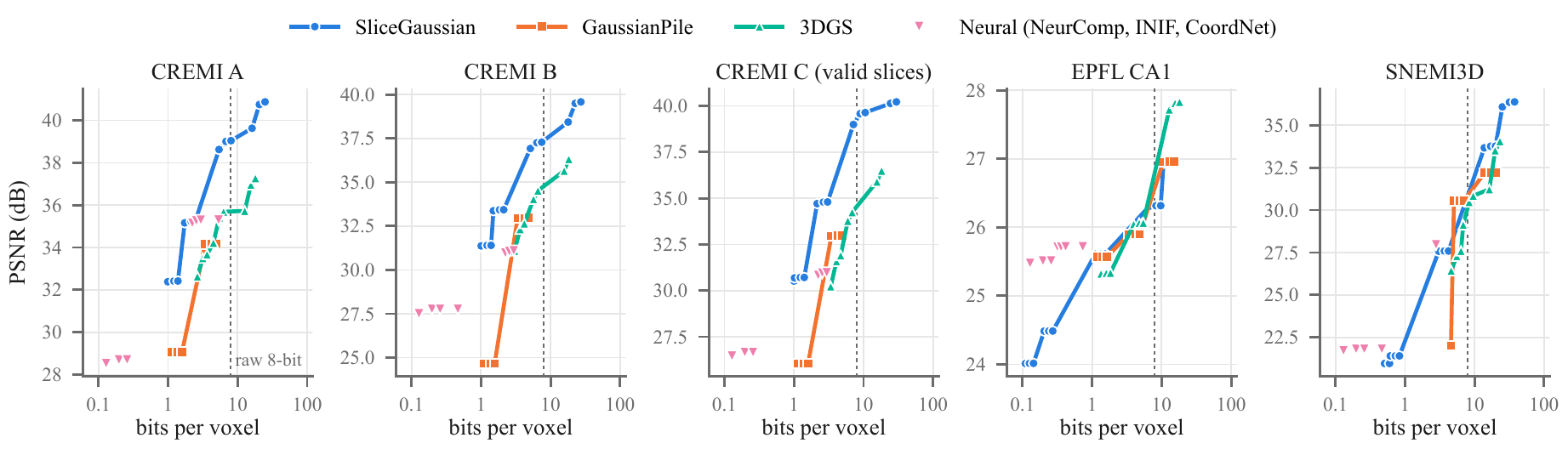}
\caption{Rate--distortion, measured on files that were written, decoded and scored. Gaussian methods, all stored with the codec of GaussianPile: the non-dominated points over all settings (SliceGaussian: $\tau_q$ from 0.05 to 0.8; GaussianPile and 3DGS: initial populations of $10^{5}$, $3 \times 10^{5}$ and $10^{6}$ Gaussians) and three precisions of the codec. Neural representations: the non-dominated points of NeurComp, INIF and CoordNet together, their weights stored at five precisions with LZMA. Dashed line: the uncompressed 8-bit volume.}
\label{fig:rd}
\end{figure}

To compare the storage costs of continuous volumetric representations, we measure the size of each representation as a file, with the protocol of Sec.~\ref{sec:setup}. This comparison concerns Gaussian and implicit neural representations, rather than conventional video compression. Every point in Fig.~\ref{fig:rd} is a file that was written with all the information needed to decode it, decoded, and scored on the whole volume. For SliceGaussian the rate is varied through $\tau_q$, and for GaussianPile and 3DGS through the size of the initial population. All Gaussian representations are stored with the codec that GaussianPile proposes for its own models~\cite{kong2026gaussianpile}, so that none is disadvantaged by the coding. The Gaussians are sorted along a Morton curve of their quantised centres. Centres are quantised to 14 bits per axis, log-scales and the three free components of the unit quaternion to 12 bits, and each stream is delta-coded and compressed with LZMA; we also use 12/10 and 16/14 bits. GaussianPile's opacity is quantised on $[0, 1]$, as in its codec. The quantities that it does not have, the amplitude of SliceGaussian, which may be negative, and the grey value of 3DGS, are quantised with the same number of bits on their own range. The neural representations have no codec of their own; their weights are stored at 32 or 16 bits or quantised to 16, 12 or 8 bits, and compressed with LZMA. With a generic coding of the Gaussians, quantisation of each parameter followed by LZMA, the files are 6--26\% larger, and the order of the methods is the same. With this coding protocol, SliceGaussian has the best trade-off of the Gaussian methods at every rate on CREMI. At the default precision of the codec it reaches 39.01 / 37.26 / 39.58\,dB at 6.4--9.0\,bits per voxel, within 0.07\,dB of its unquantised result. 3DGS with $10^{6}$ Gaussians needs 15.5--15.7\,bits per voxel and reaches 35.66--36.96\,dB, 0.47--0.92\,dB below its unquantised result, and GaussianPile needs 13.5\,bits per voxel for 31.11--32.33\,dB. SliceGaussian thus reaches a higher quality with less than half of their rate. On EPFL and SNEMI3D, however, the order depends on the rate. SliceGaussian is the best of the Gaussian methods at the lowest rates, with populations from the larger values of $\tau_q$. At intermediate rates, between about 4 and 8 bits per voxel on EPFL and 6 and 16 on SNEMI3D, GaussianPile and 3DGS with $3 \times 10^{5}$ Gaussians are higher. At the highest rates 3DGS reaches the highest PSNR on EPFL, 27.8\,dB against 26.95\,dB for SliceGaussian with $\tau_q = 0.05$, whereas on SNEMI3D SliceGaussian is the highest, at 36.4\,dB. As in Sec.~\ref{sec:neural}, the scores on these volumes are against noisy data. Compared with the Gaussian representations, the neural representations are the smallest models: NeurComp and INIF need 0.2--0.7\,bits per voxel, and CoordNet 2.2--5.3. NeurComp and INIF reach 24.8--28.7\,dB on CREMI, below every SliceGaussian population, at rates that no Gaussian method reaches; they extend the range of learned representations to lower rates. CoordNet is comparable with SliceGaussian at equal rate on CREMI~A, 35.15\,dB at 2.2\,bits per voxel against 35.23\,dB at 2.2, and below it on B and C, by 2.4 and 3.8\,dB at 1.9--3.0\,bits per voxel.

\subsection{Other neural EM volumes}
\label{sec:neural}
\begin{table}[!htbp]
\centering
\caption{EPFL CA1 and SNEMI3D (seed 0), every method with its CREMI settings. PSNR, SSIM: against the measured volume. Size: Gaussians, or network parameters in brackets. ``At our count'': the baseline started from and capped at the final count of SliceGaussian on that volume. $\beta$: share of the estimated noise that is reproduced, and PSNR against the volume smoothed by one voxel (Sec.~\ref{sec:setup}); both for EPFL only. ‡: re-estimation stopped at the safety limit of $10^{6}$ Gaussians. Bold: best of each column.}
\label{tab:neural}
\footnotesize
\resizebox{\textwidth}{!}{%
\begin{tabular}{@{}lccccc@{\hspace{1.2em}}ccc@{}}
\toprule
 & \multicolumn{5}{c}{\textbf{EPFL CA1}} & \multicolumn{3}{c}{\textbf{SNEMI3D}} \\
\cmidrule(r{1.2em}){2-6}\cmidrule{7-9}
\textbf{Method} & \textbf{Size} & \textbf{PSNR} & \textbf{SSIM} & $\boldsymbol{\beta}$ & \textbf{PSNR, smoothed} & \textbf{Size} & \textbf{PSNR} & \textbf{SSIM} \\
\midrule
SliceGaussian (ours) & 607,351 & 26.32 & 0.761 & 0.13 & 33.42 & 1,000,000 ‡ & 33.77 & 0.988 \\
\midrule
GaussianPile & 952,961 & 26.96 & 0.827 & 0.33 & 29.35 & 1,010,587 & 32.22 & 0.984 \\
3DGS & 999,453 & 27.83 & 0.862 & 0.45 & 28.49 & 1,029,347 & 34.24 & 0.990 \\
SAD-GS, budget $10^{6}$ & 997,533 & \textbf{28.01} & \textbf{0.868} & 0.48 & 28.26 & 997,788 & \textbf{34.43} & \textbf{0.991} \\
\midrule
GaussianPile, at our count & 602,642 & 26.38 & 0.797 & 0.24 & 30.15 & 999,999 & 32.19 & 0.984 \\
3DGS, at our count & 607,006 & 26.89 & 0.824 & 0.33 & 29.24 & 999,998 & 33.76 & 0.990 \\
SAD-GS, at our count & 605,753 & 27.05 & 0.829 & 0.36 & 29.00 & 997,815 & \textbf{34.43} & \textbf{0.991} \\
\midrule
NeurComp & (203,881) & 25.72 & 0.714 & 0.02 & \textbf{35.99} & (162,320) & 20.76 & 0.711 \\
INIF & (127,997) & 25.51 & 0.702 & \textbf{0.01} & 35.02 & (102,242) & 21.80 & 0.803 \\
CoordNet & (1,486,148) & 25.70 & 0.725 & 0.05 & 34.06 & (1,486,148) & 27.95 & 0.955 \\
\bottomrule
\end{tabular}}
\end{table}

\begin{figure}[!htbp]
\centering
\includegraphics[width=\textwidth]{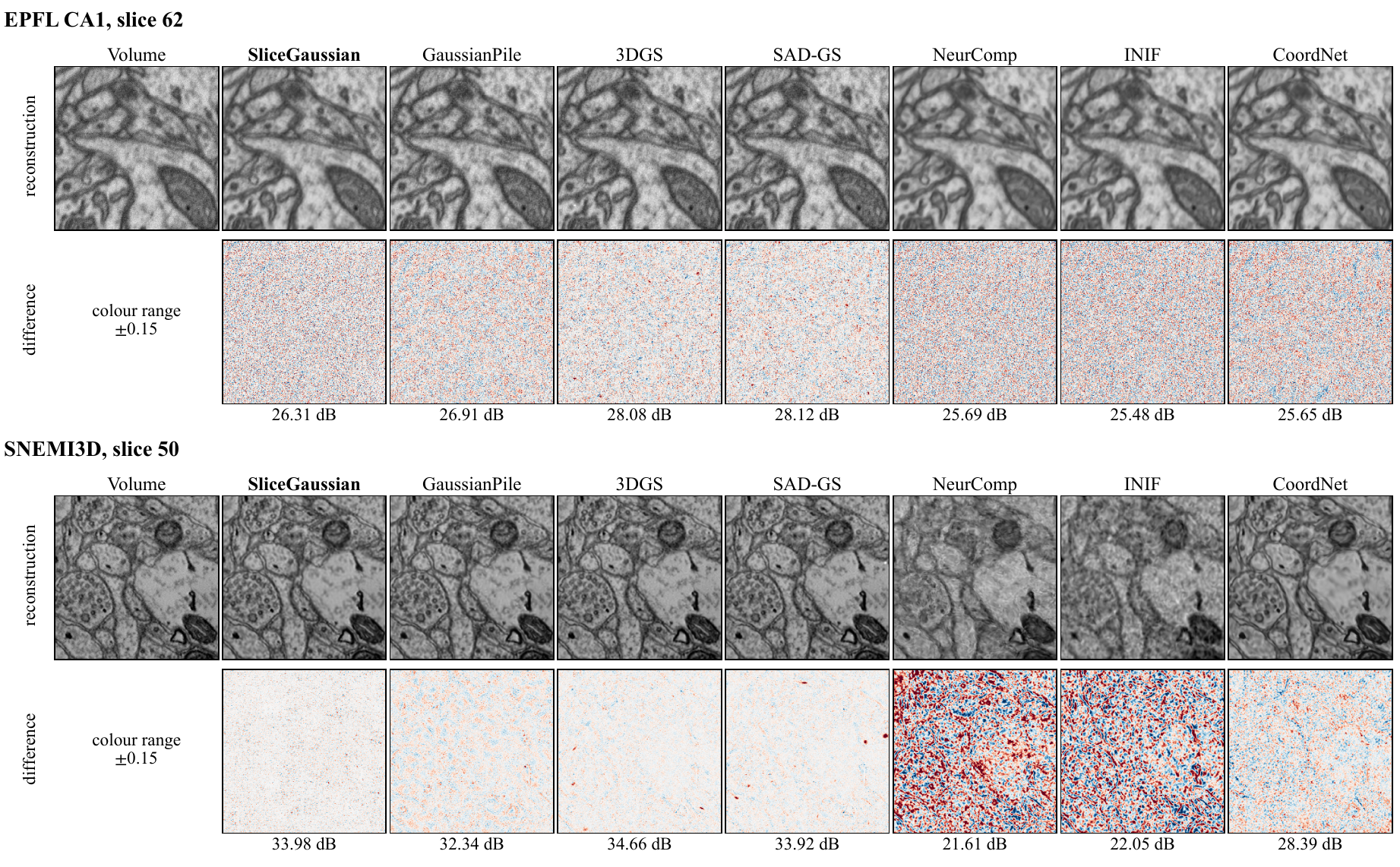}
\caption{One slice of EPFL CA1 and of SNEMI3D for the methods of Table~\ref{tab:neural} without a matched count (seed 0). Top of each block: reconstruction. Bottom: difference from the measured volume, from $-0.15$ to $0.15$. Values: PSNR of the slice; Table~\ref{tab:neural} gives the scores of the volume.}
\label{fig:neural_slices}
\end{figure}

We apply all methods, with their CREMI settings, to two further electron microscopy volumes (Table~\ref{tab:neural}, Fig.~\ref{fig:neural_slices}). Both are noisier than CREMI, with estimated noise of 0.050 and 0.021 of the intensity range, against 0.010 on CREMI~A (Sec.~\ref{sec:setup}). On these volumes SliceGaussian is not the most accurate method against the measured data.

\subsubsection{EPFL CA1}
SliceGaussian reaches 26.32\,dB with 607,351 Gaussians. It is above the neural representations, by 0.6--0.8\,dB, but below GaussianPile, 3DGS and SAD-GS, by 0.64--1.69\,dB with their usual budget of about one million Gaussians. When they are limited to the same number of Gaussians as SliceGaussian, the difference shrinks to 0.06--0.73\,dB, but they remain ahead, and their SSIM is also higher.

The difference images in Fig.~\ref{fig:neural_slices} are dominated by noise for every method, so a higher score against the measured data can also mean that more of the noise is reproduced. The measure $\beta$ suggests that this is part of the explanation. GaussianPile, 3DGS and SAD-GS reproduce 33--48\% of the estimated noise with about one million Gaussians and 24--36\% at our count, SliceGaussian 13\%, and the neural representations 1--5\%. Against the volume smoothed by one voxel, the order is reversed among the Gaussian methods: SliceGaussian reaches 33.42\,dB, and the others 28.26--29.35\,dB with about one million Gaussians and 29.00--30.15\,dB at our count. A smoothed reference favours smooth reconstructions, as the scores of the neural representations show, so this indicates, rather than proves, that the lead of the other Gaussian methods includes reproduced noise.

\subsubsection{Summary}
The advantage of SliceGaussian on CREMI does not carry over unchanged to noisier volumes. There, the methods that adapt their population during training score at least as high against the measured data, and on EPFL even at the same number of Gaussians. Two properties of SliceGaussian contribute: its population estimate treats noise as fine structure, which costs it its advantage in count on SNEMI3D, and its additive field, which couples neighbouring slices, reproduces less of the noise than the other Gaussian methods. Whether this second property is an advantage depends on whether the reconstruction should reproduce the measured data, noise included, or the underlying structure.

\section{Ablation study}
\label{sec:analysis}
This section follows the structure of Sec.~\ref{sec:methodology}: it examines the stages of Phase~I, then Phase~II, the re-estimation between cycles, the behaviour under noise and the sensitivity to the settings. All analyses use CREMI unless stated otherwise, and populations are compared at equal count wherever the count could otherwise explain a difference.

\subsection{Phase I: Frequency-Aware Population Estimation}
\label{sec:analysis-phase1}

\subsubsection{Multiscale volumetric frequency analysis}
\label{sec:wavelength}
\begin{figure}[!htbp]
\centering
\includegraphics[width=0.72\textwidth]{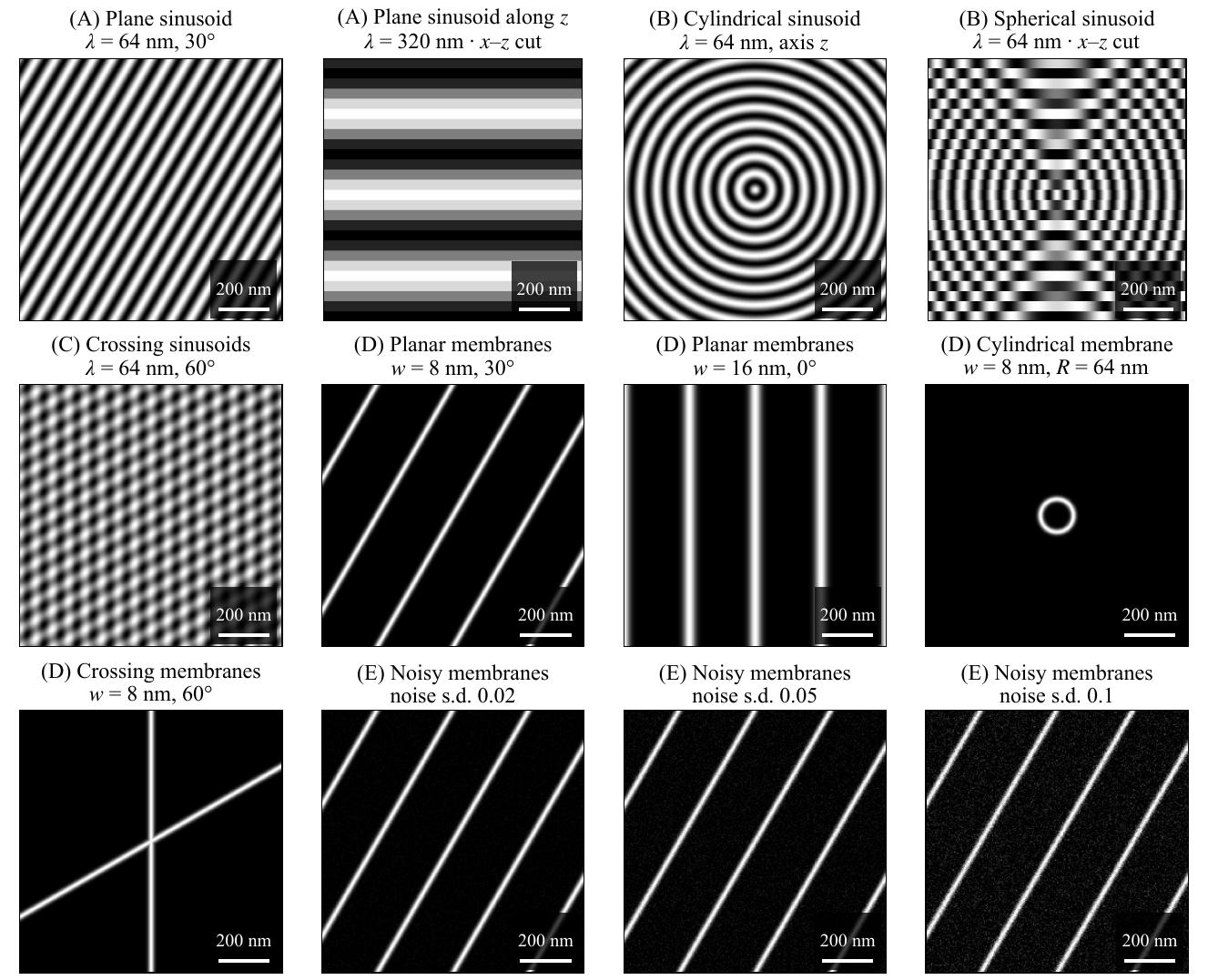}
\caption{Synthetic volumes of Table~\ref{tab:wavelength}: one slice of each, lettered as in Fig.~\ref{fig:wavelength_answer} (central $x$--$y$ slice unless marked; scale bars 200\,nm). The $x$--$z$ cut of (A) shows the 40\,nm slices as horizontal bands, and that of (B) is aliased where the 64\,nm wave runs along $z$, below the 80\,nm Nyquist limit of the slices.}
\label{fig:synthetic_slices}
\end{figure}

\begin{figure}[!htbp]
\centering
\includegraphics[width=\textwidth]{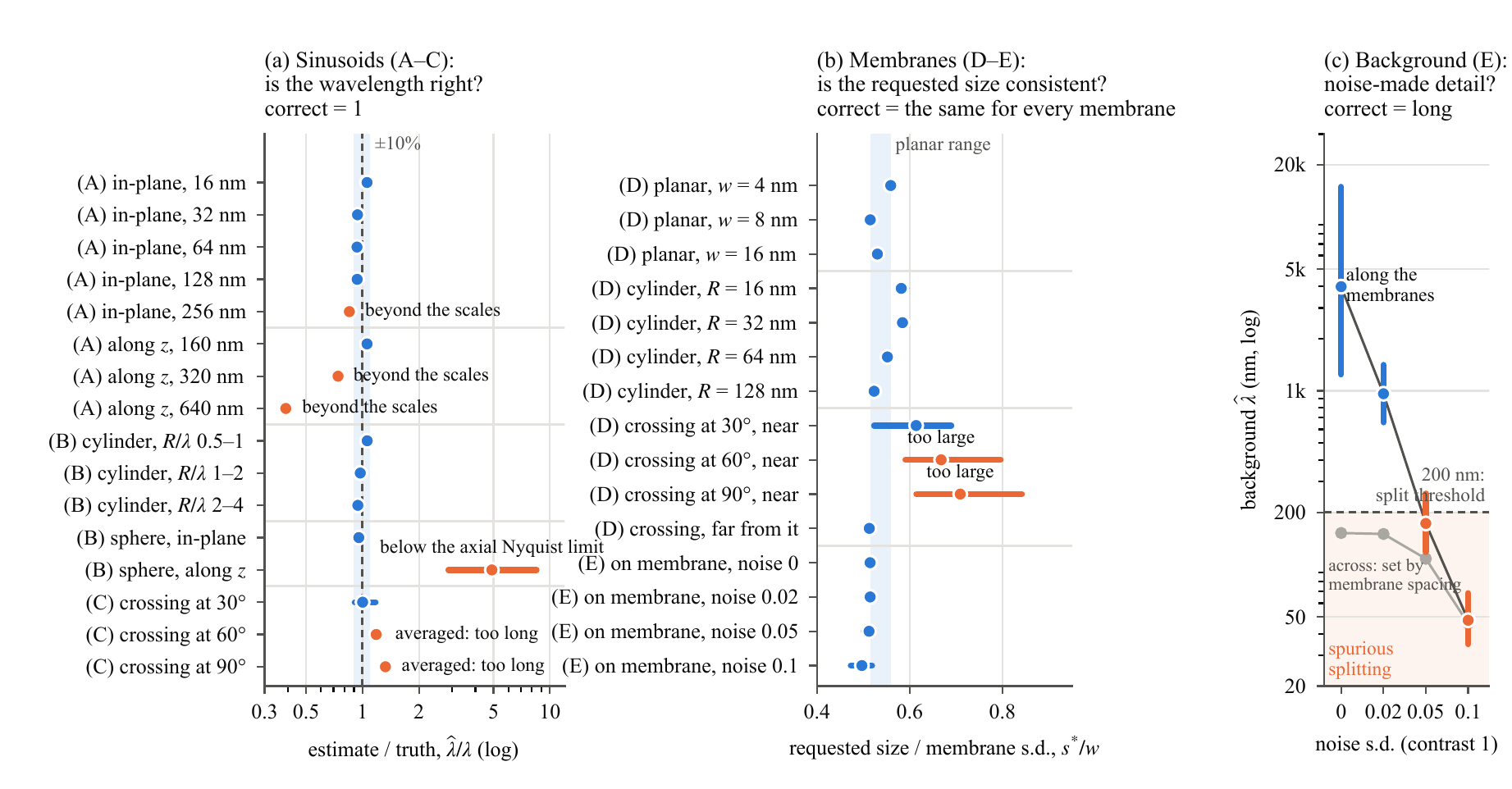}
\caption{Does Phase~I estimate the local wavelength correctly? The results of Table~\ref{tab:wavelength}. Dots: median over the evaluated voxels; bars: 10th--90th percentile. Blue: Phase~I behaves as it should; orange: biased, with the reason. (a) Sinusoids: estimated over true wavelength (correct: 1; shaded: $\pm$10\%). (b) Membranes: Gaussian size requested across the membrane over its standard deviation, $s^{*}/w$ (correct: the same for every membrane; shaded: range over planar membranes). (c) Empty background between noisy membranes: estimated wavelength along the membranes (correct: long, i.e.\ no splitting) against the 200\,nm below which a 20\,nm parent is split; grey: across the membranes, set by their 256\,nm spacing.}
\label{fig:wavelength_answer}
\end{figure}

To test whether Phase~I estimates the local wavelength correctly, we analyse synthetic volumes whose structure is known, with the geometry of the CREMI crops ($125 \times 256 \times 256$ voxels at $40 \times 4 \times 4$\,nm) and the unchanged settings of Phase~I (Table~\ref{tab:wavelength}, Figs.~\ref{fig:synthetic_slices} and~\ref{fig:wavelength_answer}). For plane sinusoids with in-plane wavelengths of 16--128\,nm, the estimate is within $-7$\% to $+6$\% of the truth, and the axis of strongest frequency is within 1.3$^\circ$ of the wave vector, except at 16\,nm, four pixels per period, where it is 5.9$^\circ$. Above about four times the largest scale of the analysis the estimate saturates: 256\,nm in the image plane is read as 218\,nm. This changes no decision at the default settings, since a parent of standard deviation 20\,nm is split only where the wavelength is shorter than $20/\tau_q = 200$\,nm. Curvature in the image plane causes no bias. On spheres, the estimate fails only where the radial direction points along $z$, where a 64\,nm wave is below the 80\,nm Nyquist limit of the slices and is absent from the sampled volume.

For membranes with a Gaussian profile of standard deviation $w$, the estimate is not a wavelength in the sinusoidal sense, but it is a consistent measure of thickness: $\tau_q = 0.1$ requests Gaussians of 0.51--0.58\,$w$ for $w$ = 4--16\,nm, at both orientations and radii of curvature from 2 to 16\,$w$, and noise up to 0.1 of the contrast changes this by less than 4\%.

The estimate is wrong in two situations. Where structures cross, the energy-weighted average makes the wavelength along each normal up to 32\% too long, and near crossing membranes Phase~I requests Gaussians up to 40\% larger than far from the crossing. In empty regions of noisy volumes, noise reads as fine detail: between membranes the estimated wavelength falls below the split threshold from a noise level of about 0.05 of the contrast, so empty regions are subdivided (Fig.~\ref{fig:phase1_triggers}). The range of scales of the analysis is a further setting that matters: a largest scale of 16\,nm instead of 64\,nm places the same number of Gaussians better (Sec.~\ref{sec:sensitivity}).

\begin{table}[!htbp]
\centering
\caption{Reliability of the directional wavelength on synthetic volumes with the geometry of CREMI (median over the evaluated voxels). $\widehat{\lambda}/\lambda$: estimated over true wavelength (correct: 1). $s^*/w$: Gaussian size requested across a membrane, $\tau_q\widehat{\lambda}$, over its standard deviation $w$ (correct: the same for every membrane). Background: voxels at least 64\,nm from every membrane.}
\label{tab:wavelength}
\small
\begin{tabular}{@{}p{0.5\linewidth}lp{0.28\linewidth}@{}}
\toprule
\textbf{Volume and setting} & \textbf{Measure} & \textbf{Median estimate} \\
\midrule
Plane sinusoid in-plane, $\lambda$ = 16 / 32 / 64 / 128\,nm & $\widehat{\lambda}/\lambda$ & 1.05--1.06 / 0.94 / 0.93 / 0.94 \\
Plane sinusoid in-plane, $\lambda$ = 256\,nm & $\widehat{\lambda}/\lambda$ & 0.85 (saturates) \\
Plane sinusoid along $z$, $\lambda$ = 160 / 320 / 640\,nm & $\widehat{\lambda}$ (nm) & 169 / 237 / 249 (saturates) \\
Cylindrical sinusoid, $\lambda$ = 64\,nm, $R/\lambda$ = 0.5--1 / 1--2 / 2--4 & $\widehat{\lambda}/\lambda$ & 1.06 / 0.97 / 0.94 \\
Spherical sinusoid, $\lambda$ = 64\,nm, wave in-plane / along $z$ & $\widehat{\lambda}/\lambda$ & 0.95 / 4.90 (below axial Nyquist) \\
Two crossing sinusoids, 30$^\circ$ / 60$^\circ$ / 90$^\circ$ & $\widehat{\lambda}/\lambda$ & 1.00 / 1.18 / 1.32 \\
Planar membrane, $w$ = 4 / 8 / 16\,nm & $s^*/w$ & 0.56 / 0.52 / 0.53 \\
Cylindrical membrane, $w$ = 8\,nm, $R$ = 16 / 32 / 64 / 128\,nm & $s^*/w$ & 0.58 / 0.58 / 0.55 / 0.52 \\
Crossing membranes, 30$^\circ$ / 60$^\circ$ / 90$^\circ$, near the crossing & $s^*/w$ & 0.61 / 0.67 / 0.71 (0.51 far) \\
Noisy membrane, noise 0 / 0.02 / 0.05 / 0.1, on the membrane & $s^*/w$ & 0.52 / 0.52 / 0.51 / 0.50 \\
Same, background along the membranes & $\widehat{\lambda}$ (nm) & 3,974 / 962 / 173 / 48 \\
\bottomrule
\end{tabular}
\end{table}

\subsubsection{Local 3D structure and orientation}
\label{sec:components}
\begin{figure}[!htbp]
\centering
\includegraphics[width=\textwidth]{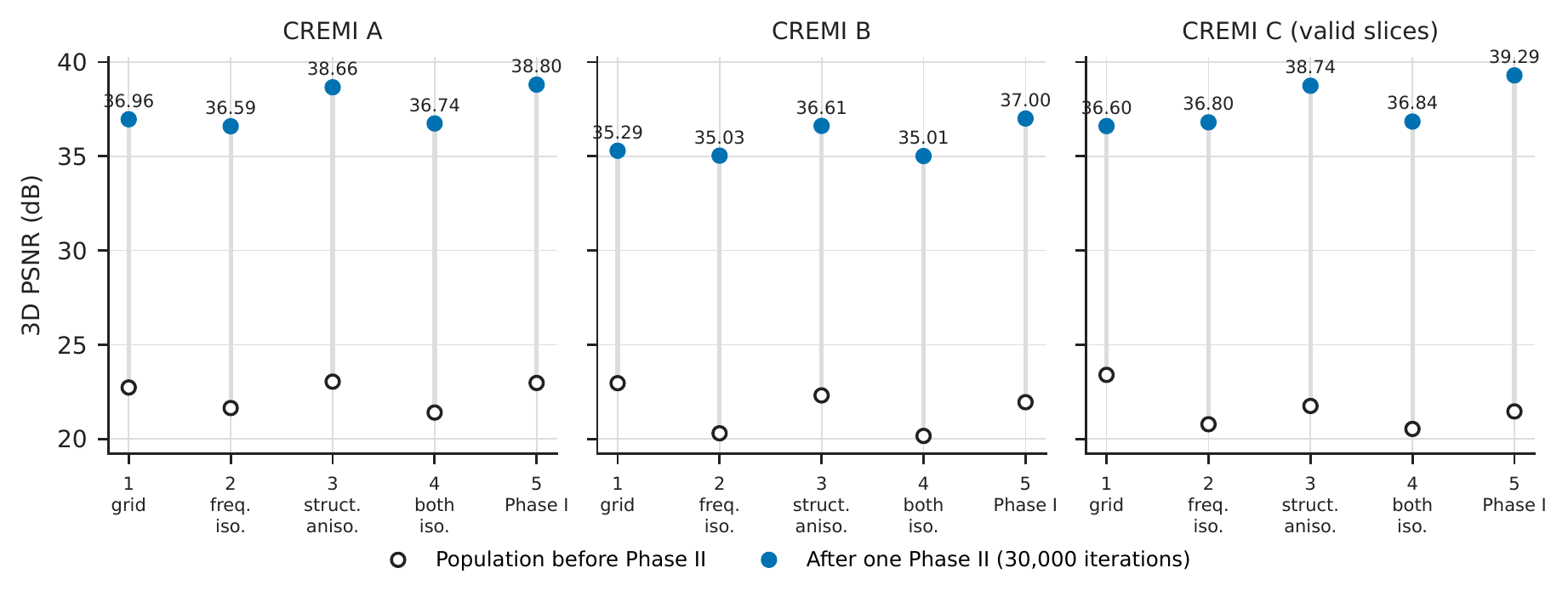}
\caption{PSNR of the five populations of Table~\ref{tab:cases} before Phase~II (open) and after one Phase~II of 30,000 iterations (filled). All have the same number of Gaussians on each volume.}
\label{fig:components}
\end{figure}

Phase~I combines three sources of information: the wavelength, the structure tensor and the anisotropic subdivision. Five populations isolate them, all with the count of the default Phase~I (419,707 / 358,757 / 496,167 Gaussians, by bisection on each threshold), each optimised by the same Phase~II of 30,000 iterations without re-estimation (Table~\ref{tab:cases}, Fig.~\ref{fig:components}). Case~1 is the uniform grid of candidates; Case~2 splits them isotropically according to the wavelength; Case~3 orients them by the structure tensor and splits them anisotropically without the wavelength; Case~4 uses wavelength and structure but splits every axis as often as the most violating one; Case~5 is Phase~I.

Before Phase~II all populations lie between 20.2 and 23.4\,dB, and the uniform grid is even the best on B and C, so initial scores do not predict trained ones. After Phase~II, Phase~I ends highest on every volume. Orientation by the structure tensor carries most of the gain: the structure-only population ends 1.32--2.14\,dB above the uniform grid. On top of the structure, the wavelength adds 0.14 / 0.39 / 0.55\,dB (Case~5 against Case~3), and without anisotropic subdivision it adds nothing ($-$0.37 to +0.20\,dB, Case~2 against Case~1). Figs.~\ref{fig:case1}--\ref{fig:cases_c} show the populations on one slice of each volume.

\begin{table}[!htbp]
\centering
\caption{Components of Phase~I at equal count (CREMI; PSNR in dB before / after one Phase~II of 30,000 iterations without re-estimation; seed 0). Bold: best after Phase~II.}
\label{tab:cases}
\small
\begin{tabular}{@{}lccc@{}}
\toprule
\textbf{Population} & \textbf{A} & \textbf{B} & \textbf{C} \\
\midrule
1: uniform grid & 22.73 / 36.96 & 22.96 / 35.29 & 23.40 / 36.60 \\
2: wavelength, isotropic split & 21.64 / 36.59 & 20.30 / 35.03 & 20.78 / 36.80 \\
3: structure only, anisotropic split & 23.04 / 38.66 & 22.31 / 36.61 & 21.75 / 38.74 \\
4: wavelength and structure, isotropic split & 21.40 / 36.74 & 20.16 / 35.01 & 20.53 / 36.84 \\
5: Phase~I & 22.97 / \textbf{38.80} & 21.95 / \textbf{37.00} & 21.46 / \textbf{39.29} \\
\bottomrule
\end{tabular}
\end{table}

\subsubsection{Gaussian-to-volume directional matching}
\label{sec:matching}
Consistent with the methodology in Sec.~\ref{sec:directional_matching}, the directional frequency is defined using the trace-normalised structure tensor of the smoothed volume $V_s$:
\[
\begin{aligned}
J_s(x) &= G_\rho * \left(\nabla V_s(x)\nabla V_s^T(x)\right),\\
\hat J_s(x) &= \frac{J_s(x)}{\operatorname{tr}(J_s(x))+\epsilon},\\
k^2(x,u) &= \sum_s w_s(x)k_s^2u^T\hat J_s(x)u.
\end{aligned}
\]
The experimental formulation follows Eq.~\eqref{eq:k}: the DoG band energies determine the weights $w_s(x)$, while the trace-normalised tensors $\hat J_s(x)$ of the smoothed volumes determine the directional gradient-energy contributions. The same level-derived tensors are aggregated to orient the candidate Gaussians, as described in Sec.~\ref{sec:phase1}.

\paragraph{Volume or per-slice analysis}
\label{sec:2d3d}
As an image-space control, we run Phase~I with every filter, gradient and structure tensor restricted to the slice plane: the scale space smooths only within the slice, axial derivatives are set to zero, and no Gaussian is split for axial detail. Both analyses are matched by bisection on $\tau_q$ to the count of the default Phase~I (the per-slice analysis needs $\tau_q$ = 0.110 / 0.121 / 0.112) and followed by the same Phase~II of 30,000 iterations without re-estimation (CREMI, seed 0). Table~\ref{tab:2d3d} gives the scores.

\begin{table}[!htbp]
\centering
\caption{Volume (3D, default) versus per-slice (2D) analysis in Phase~I (CREMI A / B / C; seed 0), at the count of the default Phase~I (419,707 / 358,757 / 496,167), one Phase~II of 30,000 iterations. PSNR in dB. Bold: best of each column for each volume.}
\label{tab:2d3d}
\footnotesize
\resizebox{\columnwidth}{!}{%
\begin{tabular}{@{}lccc@{}}
\toprule
\textbf{Analysis} & \textbf{Before Phase~II} & \textbf{After Phase~II} & \textbf{MAE after} \\
\midrule
Volume (3D) & \textbf{22.97} / \textbf{21.95} / \textbf{21.46} & 38.80 / 37.00 / 39.29 & 0.0086 / 0.0106 / 0.0080 \\
Per slice (2D) & 22.71 / 21.81 / 21.16 & \textbf{38.89} / \textbf{37.44} / \textbf{39.61} & \textbf{0.0085} / \textbf{0.0100} / \textbf{0.0077} \\
\bottomrule
\end{tabular}}
\end{table}

On CREMI, the per-slice analysis ends higher. Before optimisation, the 3D population is 0.14--0.30\,dB better; after the same Phase~II, the per-slice population is 0.09 / 0.44 / 0.32\,dB better, at the same count and analysis time (2.5--2.8\,s). The 3D analysis spends part of the count on axial subdivision, whereas the per-slice analysis places the same number of Gaussians within the slices. With 40\,nm between slices and 4\,nm within them, the axial wavelength is rarely resolved by the slice spacing, so axial children add little that Phase~II cannot reach by moving and stretching Gaussians. In the default 3D population, splits along axes within 45° of the $z$ axis account for 1.0 / 5.8 / 3.9\% of the count, and the per-slice advantage follows the same order across the volumes; this supports the explanation but, with three volumes, does not prove it. On this data, the gain of Phase~I therefore comes from per-axis anisotropic subdivision within the slices, and measuring axial structure does not help. We therefore repeat the control on isotropic EPFL CA1, with 5\,nm spacing along every axis (Table~\ref{tab:2d3d_epfl}). Both arms use the level-derived tensors of Sec.~\ref{sec:directional_matching}, the same loss and renderer, and one uninterrupted Phase~II of 30,000 updates without re-estimation. We use three paired seeds and match both populations by bisection on $\tau_q$ to a shared budget of 100,000 Gaussians. This budget was selected before the matched fits because the per-slice arm, with the default parent grid and at most four children per in-plane axis, cannot exceed 129,792 Gaussians; the default 3D population has 210,509. The achieved counts differ from the target by at most three Gaussians.

\begin{table}[!htbp]
\centering
\caption{3D versus per-slice Phase~I on isotropic EPFL CA1, at a shared target of 100,000 Gaussians, followed by 30,000 Phase~II updates without re-estimation. Mean $\pm$ sample standard deviation over three paired seeds. PSNR, SSIM and MAE are measured against the recorded volume. Time: total fitting time including initialisation and the final adequacy check, excluding evaluations and model writing; Phase~I time is also shown separately.}
\label{tab:2d3d_epfl}
\small
\resizebox{\textwidth}{!}{%
\begin{tabular}{@{}lcccccc@{}}
\toprule
\textbf{Analysis} & \textbf{Gaussians} & \textbf{PSNR (dB)} & \textbf{SSIM} & \textbf{MAE} & \textbf{Phase I (s)} & \textbf{Fitting (s)} \\
\midrule
Volume (3D) & $99{,}998.3 \pm 0.6$ & $25.712 \pm 0.001$ & $0.71714 \pm 0.00004$ & $0.04077 \pm 0.00001$ & $2.77 \pm 0.01$ & $142.6 \pm 1.4$ \\
Per slice (2D) & $99{,}998.0 \pm 1.0$ & $25.108 \pm 0.002$ & $0.69056 \pm 0.00002$ & $0.04328 \pm 0.00001$ & $2.15 \pm 0.00$ & $141.6 \pm 0.3$ \\
\bottomrule
\end{tabular}}
\end{table}

On this isotropic crop, the 3D population finishes higher in every paired run: its PSNR advantage is 0.601--0.607\,dB (mean 0.605\,dB, sample standard deviation 0.003\,dB), with higher SSIM and lower MAE at essentially identical count and similar fitting time. Unlike the CREMI control, this result supports a benefit from including axial information in population analysis on the tested isotropic crop. The comparison changes the filtering, directional tensors and allocation together, so it does not isolate axial subdivision alone. EPFL also differs from CREMI in tissue and noise, and its measured volume is not a noise-free reference; the reversal therefore does not establish sampling isotropy as the sole cause or demonstrate general superiority of 3D analysis.

\subsubsection{Spatially robust support aggregation}
\label{sec:support}
\begin{figure}[!htbp]
\centering
\includegraphics[width=\textwidth]{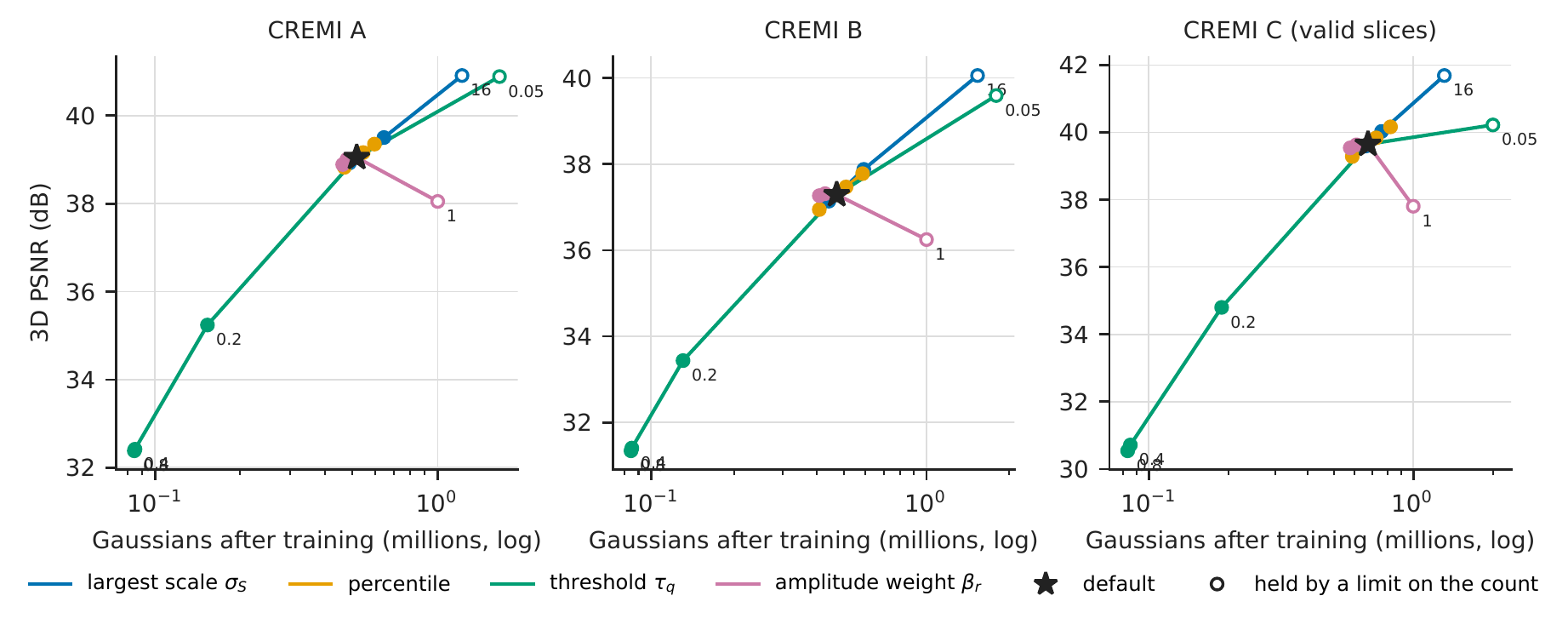}
\caption{PSNR against the number of Gaussians after training for each parameter of Table~\ref{tab:sensitivity} (log scale; CREMI, seed 0). Each line joins the tested values of one parameter; the star is the default, shared by all lines. Open markers: runs held by a limit on the count. The largest scale ratio is not drawn: its three values coincide with the default.}
\label{fig:sensitivity}
\end{figure}

Stage~5 summarises the violation over the support of each candidate by its 90th percentile. Replacing it by the 75th or 95th percentile or by the maximum moves the method along the trade-off between fidelity and size, in the same way as the threshold: the 75th percentile gives 38.83 / 36.94 / 39.28\,dB with 0.41--0.59 million Gaussians, and the maximum 39.35 / 37.78 / 40.16\,dB with 0.59--0.82 million (Table~\ref{tab:sensitivity}, Fig.~\ref{fig:sensitivity}). The percentile is therefore a second control of the count rather than a source of accuracy at a given count.

\subsubsection{Initial frequency-aware anisotropic densification}
\label{sec:densification}
\begin{figure}[!htbp]
\centering
\includegraphics[width=\textwidth]{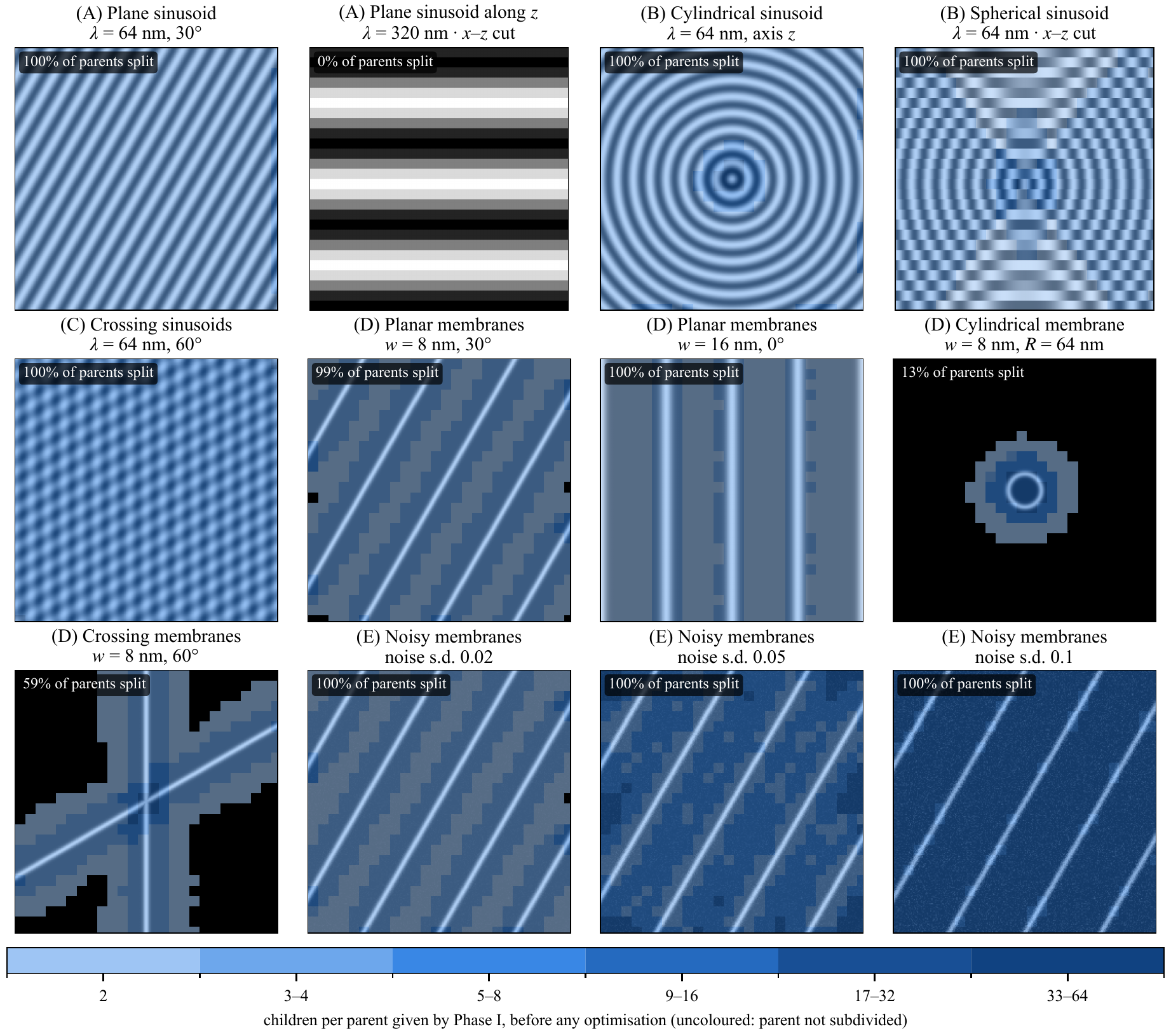}
\caption{Where Phase~I subdivides, on the synthetic volumes of Table~\ref{tab:wavelength}, before any optimisation. Each parent (40\,nm grid) on the shown slice is shaded by the number of children it receives, $n_{1}n_{2}n_{3}$; uncoloured parents are not subdivided. Label: share of the parents on the slice that are subdivided. A 320\,nm wave along $z$ is coarser than the split threshold and is not subdivided; around the isolated cylindrical membrane only the membrane and its neighbourhood are; crossing membranes receive the most children at the junction; increasing noise subdivides the empty background between membranes more and more finely (268k, 490k and 1.24M Gaussians at noise 0.02, 0.05 and 0.1).}
\label{fig:phase1_triggers}
\end{figure}

Anisotropic subdivision is the largest single component: with the same wavelength and orientation, Phase~I is 2.06 / 1.99 / 2.45\,dB above the population that splits every axis as often as the most violating one (Case~4 in Table~\ref{tab:cases}). Fig.~\ref{fig:phase1_triggers} shows where Phase~I subdivides on the synthetic volumes. The remainder of this subsection asks where and when Gaussians should be added.

\paragraph{Where and when to allocate}
\label{sec:allocation}
Phase~I decides both where Gaussians are added and that they are added before training. To separate the two, we compare five allocation arms at exactly the count of the default Phase~I (419,707 / 358,757 / 496,167 on CREMI A / B / C), with the same additive field, renderer, loss, slices, learning rates, split operator and least-squares transfer of amplitudes (seed 0, 30,000 updates). \emph{Phase~I} is our population. \emph{Violation, offline} computes a tree of binary splits ranked by the violation ratio once and applies all of it before training; \emph{violation, frozen replay} applies exactly the same splits at three later allocation rounds; \emph{violation, adaptive online} and \emph{structure, adaptive online} recompute their scores on the fitted Gaussians at each round, by violation or by structure energy. All arms start from the same oriented parents and restart the optimiser at the same updates. We run three schedules: late rounds after updates 7,500, 15,000 and 22,500, and early rounds after updates 1,000, 2,000 and 3,000, or all at update 1,000. Table~\ref{tab:allocation} gives the final PSNR.

\begin{table}[!htbp]
\centering
\caption{Allocation arms at the count of the default Phase~I (CREMI A / B / C; seed 0; 30,000 updates; PSNR in dB). Late: allocation rounds after updates 7,500, 15,000 and 22,500. Early: after updates 1,000, 2,000 and 3,000. At 1k: all splits after update 1,000. Bold: best for each schedule and volume.}
\label{tab:allocation}
\footnotesize
\resizebox{\columnwidth}{!}{%
\begin{tabular}{@{}lccc@{}}
\toprule
\textbf{Arm} & \textbf{Late} & \textbf{Early} & \textbf{At 1k} \\
\midrule
Phase~I & \textbf{38.74} / \textbf{36.88} / \textbf{39.15} & \textbf{38.74} / \textbf{36.89} / \textbf{39.14} & \textbf{38.79} / \textbf{36.97} / \textbf{39.24} \\
Violation, offline & 38.38 / 36.55 / 38.58 & 38.38 / 36.56 / 38.57 & 38.51 / 36.69 / 38.77 \\
Violation, frozen replay & 37.43 / 35.63 / 37.23 & 38.36 / 36.54 / 38.53 & 38.50 / 36.68 / 38.76 \\
Violation, adaptive online & 37.41 / 35.57 / 37.19 & 38.35 / 36.51 / 38.51 & 38.52 / 36.69 / 38.76 \\
Structure, adaptive online & 37.20 / 35.12 / 36.42 & 38.19 / 36.13 / 37.87 & 38.37 / 36.31 / 38.14 \\
\bottomrule
\end{tabular}}
\end{table}

\emph{When} to split matters only if the splits come late. With late rounds, offline allocation ends 0.91--1.35\,dB above frozen replay of the same splits and reaches the final PSNR of GaussianPile in 31.6 / 32.5 / 40.5\,s instead of 86.5 / 85.3 / 90.1\,s. These times were measured with the earlier renderer, before the kernels of Sec.~\ref{sec:implementation}, and compare the arms with one another rather than with the times of Sec.~\ref{sec:time}. With early rounds the difference nearly vanishes, to 0.022--0.038\,dB, or 0.007--0.011\,dB with all splits at update 1,000, and replay then reaches the same target as early as offline allocation or earlier. The late-split advantage therefore comes from training the final population for longer, not from applying the violation criterion before training.

\emph{Where} to split matters under every schedule. Phase~I ends 0.27--0.57\,dB above every violation-based arm and 0.42--2.73\,dB above the structure-based arm, and it reaches the target first, in 17.5--28.7\,s with the same earlier renderer. The violation ratio of Phase~I and the violation-based arms is the same; what differs is the subdivision itself. Phase~I splits each parent along each of its axes as often as its violation requires, up to four times, whereas the arms add binary splits along the most violating axis of the highest-ranked Gaussians.

\subsection{Phase II: Fixed-Population Gaussian Optimisation}
\label{sec:analysis-phase2}

\subsubsection{Independence from the estimator}
\label{sec:estimators}
Phase~II needs only a set of Gaussians, so it was applied unchanged to populations from eight estimators on all five volumes: the uniform grid, random positions, a frequency-only and a structure-only estimate, Phase~I itself, and the final Gaussians of GaussianPile, 3DGS and SAD-GS (Table~\ref{tab:framework}). The Gaussians of GaussianPile convert exactly to the additive field; those of 3DGS and SAD-GS only approximately, since alpha compositing has no additive equivalent: their amplitude is set to opacity times grey value and scaled by one least-squares factor for the whole volume. Phase~II improved every population: the simple ones by 12--26\,dB on CREMI, and the finished reconstructions of GaussianPile by 5.6--6.1\,dB, of 3DGS by 1.3--2.1\,dB and of SAD-GS by 1.4--2.3\,dB relative to their own results on CREMI, and all three by 0.2--2.1\,dB on EPFL and SNEMI3D. The estimate still matters on clean data: from Phase~I with 0.36--0.50 million Gaussians, one Phase~II reaches 38.80 / 37.00 / 39.29\,dB, about as high as from the populations of 3DGS and SAD-GS with about one million. On EPFL and SNEMI3D, all estimators at the count of Phase~I end within 0.15 and 1.37\,dB of each other.

\begin{table}[!htbp]
\centering
\caption{One Phase~II (30,000 iterations, no re-estimation) on populations from different estimators (3D PSNR, dB; seed 0). Upper block: the count of the default Phase~I. Lower block: the final Gaussians of other methods (about $10^{6}$); their own results are in Tables~\ref{tab:cremi} and~\ref{tab:neural}. *: converted approximately from alpha compositing.}
\label{tab:framework}
\small
\resizebox{\textwidth}{!}{%
\begin{tabular}{@{}lcccc@{}}
\toprule
 & \multicolumn{2}{c}{\textbf{CREMI A / B / C}} & \multicolumn{2}{c}{\textbf{EPFL / SNEMI3D}} \\
\cmidrule(lr){2-3}\cmidrule(lr){4-5}
\textbf{Estimator} & \textbf{Before Phase~II} & \textbf{After Phase~II} & \textbf{Before Phase~II} & \textbf{After Phase~II} \\
\midrule
Uniform grid & 22.73 / 22.96 / 23.40 & 36.96 / 35.29 / 36.60 & 22.80 / 20.52 & 25.99 / 32.66 \\
Random positions & 12.78 / 11.49 / 12.31 & 37.83 / 36.37 / 38.11 & 12.15 / 12.35 & 26.08 / 33.53 \\
Frequency-only (anisotropic, axis-aligned) & 26.28 / 24.27 / 25.23 & 38.67 / 37.24 / 39.32 & 18.09 / 20.37 & 25.93 / 33.43 \\
Structure-only (anisotropic, oriented) & 23.04 / 22.31 / 21.75 & 38.66 / 36.61 / 38.74 & 14.63 / 17.24 & 25.95 / 32.16 \\
Phase~I (ours) & 22.97 / 21.95 / 21.46 & 38.80 / 37.00 / 39.29 & 14.81 / 17.06 & 25.95 / 32.92 \\
\midrule
GaussianPile, final Gaussians & 32.31 / 31.08 / 31.55 & 37.96 / 36.81 / 37.70 & 26.95 / 32.21 & 27.46 / 34.32 \\
3DGS, final Gaussians & 13.61 / 12.53 / 12.87* & 38.82 / 37.85 / 38.82 & 11.66 / 12.75* & 28.06 / 35.00 \\
SAD-GS, final Gaussians & 12.65 / 11.91 / 12.18* & 39.18 / 38.25 / 39.32 & 11.53 / 12.58* & 28.31 / 35.13 \\
\bottomrule
\end{tabular}}
\end{table}

\subsubsection{Loss terms}
\label{sec:loss}
Eq.~\eqref{eq:loss} adds three terms to $L_{vox}$, each with weight 0.1. We remove them one at a time from the complete method (three cycles with re-estimation) and then change each weight of the complete loss to 0.3 and 1, on CREMI~A / B / C and EPFL, with three seeds each. A term can change the final count through the re-estimations, so the count is reported with every score. Besides PSNR we report two measures of the parameters and of training: the 99th percentile of the absolute amplitudes, P99\,$|a_i|$, and the standard deviation of the PSNR over the last 2,000 iterations, which would grow if a term made training unstable. On EPFL, where only noisy data exist, we also report the PSNR against the volume smoothed by one voxel and the share $\beta$ of the noise component reproduced (Sec.~\ref{sec:setup}). On CREMI, $\beta$ is 0.91--0.97 for every variant, since $V - D$ there consists mostly of fine structure, so it does not separate the variants and is omitted. Tables~\ref{tab:loss} and~\ref{tab:loss_sweep} give the results.

\begin{table}[!htbp]
\centering
\caption{Loss ablation: the complete method (three cycles with re-estimation) with each loss, on CREMI A / B / C (C on its valid slices) and EPFL. Mean of three seeds; the standard deviation over seeds is at most 0.013\,dB in PSNR. Gaussians: final count in thousands. P99\,$|a_i|$: 99th percentile of the absolute amplitudes. Time: fitting time. Last column: PSNR against the EPFL volume smoothed by one voxel, and the share $\beta$ of the noise component reproduced. The complete loss rows are the runs of Table~\ref{tab:cremi}. Bold: best PSNR for each volume.}
\label{tab:loss}
\footnotesize
\resizebox{\textwidth}{!}{%
\begin{tabular}{@{}lccccc@{}}
\toprule
\textbf{Loss} & \textbf{PSNR (dB) $\uparrow$} & \textbf{Gaussians ($\times 10^{3}$)} & \textbf{P99\,$|a_i|$} & \textbf{Time (s)} & \textbf{EPFL smoothed (dB) / $\beta$} \\
 & A / B / C / EPFL & A / B / C / EPFL & A / B / C / EPFL & A / B / C / EPFL & \\
\midrule
$L_{vox}$ & 38.95 / 37.35 / 39.61 / 26.29 & 464 / 411 / 581 / 381 & 0.342 / 0.396 / 0.355 / 0.374 & 87 / 86 / 89 / 88 & 32.56 / 0.147 \\
$L_{vox} + \beta_{g}L_{grad}$ & 38.97 / \textbf{37.37} / 39.64 / 26.30 & 464 / 411 / 582 / 382 & 0.342 / 0.396 / 0.355 / 0.374 & 110 / 109 / 110 / 110 & 32.56 / 0.148 \\
$L_{vox} + \beta_{m}L_{multi}$ & 38.86 / 37.24 / 39.50 / 26.28 & 461 / 408 / 577 / 377 & 0.343 / 0.396 / 0.355 / 0.375 & 120 / 120 / 121 / 121 & 32.70 / 0.143 \\
$L_{vox} + \beta_{r}L_{reg}$ & \textbf{39.09} / 37.34 / \textbf{39.69} / 26.31 & 534 / 489 / 693 / 654 & 0.297 / 0.348 / 0.310 / 0.291 & 91 / 91 / 92 / 94 & 33.27 / 0.133 \\
Complete, Eq.~\eqref{eq:loss} & 39.05 / 37.28 / 39.64 / \textbf{26.32} & 519 / 473 / 674 / 608 & 0.301 / 0.352 / 0.314 / 0.302 & 145 / 145 / 147 / 148 & 33.42 / 0.130 \\
\bottomrule
\end{tabular}}
\end{table}

\begin{table}[!htbp]
\centering
\caption{Weights of the complete loss, changed one at a time from 0.1 (mean of three seeds). Gaussians: final count in thousands; ‡: the re-estimation budget of $10^{6}$ Gaussians was reached. Smoothed: PSNR against the volume smoothed by one voxel.}
\label{tab:loss_sweep}
\footnotesize
\resizebox{\columnwidth}{!}{%
\begin{tabular}{@{}lcccccc@{}}
\toprule
 & \multicolumn{2}{c}{\textbf{CREMI A}} & \multicolumn{4}{c}{\textbf{EPFL}} \\
\cmidrule(lr){2-3}\cmidrule(l){4-7}
\textbf{Weight} & \textbf{PSNR} & \textbf{$\times 10^{3}$} & \textbf{PSNR} & \textbf{$\times 10^{3}$} & \textbf{Smoothed} & \textbf{$\beta$} \\
\midrule
Default (all 0.1) & 39.05 & 519 & 26.32 & 608 & 33.42 & 0.130 \\
$\beta_{g} = 0.3$ & 39.09 & 519 & 26.33 & 607 & 33.40 & 0.132 \\
$\beta_{g} = 1$ & \textbf{39.19} & 519 & \textbf{26.39} & 603 & 33.32 & 0.140 \\
$\beta_{m} = 0.3$ & 38.90 & 500 & 26.28 & 530 & 33.59 & 0.122 \\
$\beta_{m} = 1$ & 38.45 & 479 & 26.16 & 422 & 33.65 & 0.108 \\
$\beta_{r} = 0.3$ & 38.92 & 649 & 26.23 & 1,000\,‡ & 34.27 & 0.105 \\
$\beta_{r} = 1$ & 38.04 & 1,000\,‡ & 25.76 & 1,000\,‡ & 37.33 & 0.014 \\
\bottomrule
\end{tabular}}
\end{table}

The loss terms change the fidelity little. On each volume, all variants of Table~\ref{tab:loss} lie within 0.23\,dB of each other on CREMI and within 0.04\,dB on EPFL, while the standard deviation over seeds is at most 0.013\,dB, so the differences, though small, are not seed noise. $L_{grad}$ adds 0.01--0.04\,dB and leaves the count and amplitudes unchanged. $L_{multi}$ lowers the PSNR by 0.09--0.10\,dB on CREMI and by 0.004\,dB on EPFL. $L_{reg}$ is the only term that changes the parameters: it lowers P99\,$|a_i|$ by 12--13\% on CREMI and 22\% on EPFL, and, through the re-estimations, it ends with 15--19\% more Gaussians on CREMI and 71\% more on EPFL. Its PSNR changes by $-$0.003 to +0.14\,dB. The complete loss ends 0.10 / $-$0.06 / 0.04 / 0.03\,dB from $L_{vox}$ alone. No variant is unstable: the PSNR fluctuates by 0.037--0.063\,dB over the last 2,000 iterations on CREMI and by 0.003--0.004\,dB on EPFL, about equally for every loss.

On noisy data the terms act as regularisers. On EPFL, $L_{multi}$ and $L_{reg}$ lower $\beta$ from 0.147 to 0.143 and 0.133, and the complete loss to 0.130, which raises the PSNR against the smoothed volume by 0.86\,dB, from 32.56 to 33.42\,dB, at almost unchanged PSNR against the data. Larger weights continue the trend (Table~\ref{tab:loss_sweep}): $\beta_{r} = 1$ reproduces almost no noise ($\beta$ = 0.014) and reaches 37.33\,dB against the smoothed volume, but loses 0.56\,dB against the data, reaches the budget of $10^{6}$ Gaussians, and also loses 1.01\,dB on the nearly noise-free CREMI~A, so it removes structure as well as noise. As noted in Sec.~\ref{sec:setup}, a smoothed reference favours smooth reconstructions, so these scores indicate, rather than prove, that the extra terms suppress noise.

The terms cost time. With the rendering kernels of Sec.~\ref{sec:implementation}, the loss is the largest part of an iteration, and $L_{vox}$ alone takes 86--89\,s per complete run against 145--148\,s for the complete loss: $L_{grad}$ adds 21--23\,s, $L_{multi}$ 32--34\,s and $L_{reg}$ 3--6\,s.

The default weights are not optimal for every term. Raising $\beta_{g}$ to 1 improves the PSNR on both volumes, by 0.14\,dB on CREMI~A and 0.07\,dB on EPFL, at about the same count and time, although it reproduces slightly more noise on EPFL ($\beta$ = 0.140 against 0.130). Raising $\beta_{m}$ or $\beta_{r}$ lowers the PSNR on both. All other results in this paper use the weights of 0.1 from the conference version. Overall, the choice of population matters more than the loss: the largest effect of a loss term at the default weight, 0.14\,dB, is smaller than every difference between allocation arms at the same count, 0.27--2.73\,dB (Sec.~\ref{sec:allocation}).

\subsection{Population Re-estimation Between Optimisation Cycles}
\label{sec:reest}
We compare the complete method with two controls on CREMI (seed 0, 30,000 iterations each, same loss and learning rates). \emph{Restarts only} keeps the population of Phase~I and runs the same three cycles of 10,000 iterations with a fresh optimiser each, but never subdivides. \emph{Final count, no re-estimation} bisects $\tau_q$ of Phase~I (0.087 / 0.089 / 0.085) to the final count of the complete method and runs one Phase~II of 30,000 iterations with a single optimiser. Table~\ref{tab:reest} gives the scores.

\begin{table}[!htbp]
\centering
\caption{Re-estimation controls (CREMI A / B / C; seed 0; 30,000 iterations each). Bold: best of each column for each volume.}
\label{tab:reest}
\footnotesize
\resizebox{\columnwidth}{!}{%
\begin{tabular}{@{}lccc@{}}
\toprule
\textbf{Variant} & \textbf{PSNR (dB) $\uparrow$} & \textbf{MAE $\downarrow$} & \textbf{Gaussians} \\
\midrule
Complete (re-estimation) & 39.05 / 37.29 / 39.65 & 0.0083 / 0.0102 / 0.0077 & 516,896 / 472,171 / 674,188 \\
Restarts only & 38.78 / 36.94 / 39.22 & 0.0086 / 0.0107 / 0.0081 & 419,707 / 358,757 / 496,167 \\
Final count, no re-estimation & \textbf{39.23} / \textbf{37.63} / \textbf{40.04} & \textbf{0.0081} / \textbf{0.0098} / \textbf{0.0073} & 516,894 / 472,171 / 674,181 \\
\bottomrule
\end{tabular}}
\end{table}

Re-estimation adapts the count under the specified refinement threshold, while the fixed-count control evaluates fitting with a known budget. Subdividing between cycles raises the complete method 0.27 / 0.35 / 0.43\,dB above restarts alone, with 23--36\% more Gaussians. Starting from the final count is better still: at the same count, one uninterrupted Phase~II ends 0.18 / 0.34 / 0.39\,dB above the complete method. Each re-estimation lowers the PSNR temporarily, by 5.2 and 4.4\,dB on CREMI~A, 5.7 and 5.1\,dB on B, and 7.3 and 6.5\,dB on C directly after the split (seed 0 of the runs in Table~\ref{tab:cremi}), because the least-squares children approximate their parent only along each axis and the optimiser state is reset; the next cycle spends part of its iterations recovering. The fixed-count control uses the final count obtained from the complete run, information unavailable before that run unless a budget is supplied independently. We therefore retain cyclic re-estimation as the default for the setting in which no final count is prescribed: the user specifies $\tau_q$, and refinement adapts the population to directional scale violations after optimisation. This is population adaptation rather than an intrinsic fidelity advantage at equal count. When a budget is known, a single Phase~II on a Phase~I population bisected to that budget is the more accurate choice in these experiments.

\subsection{Robustness to noise}
\label{sec:noise}
EPFL CA1 and SNEMI3D have no clean reference. We therefore add Gaussian noise of standard deviation 0.02 and 0.05 to the normalised CREMI~A volume (clipped to $[0, 1]$; the estimated noise level of CREMI~A itself is 0.010, that of SNEMI3D 0.021 and that of EPFL 0.050). The noisy volume is fitted by the complete method at $\tau_q$ = 0.2, 0.1 (default) and 0.05; by the complete method with the default $\tau_q$ and a fixed in-plane Gaussian smoothing of one pixel applied to the analysed volume only, so that training and scoring still use the noisy data; and by 3DGS. Each fit is scored against the noisy volume on which it was trained and against the clean volume (Table~\ref{tab:noise}; seed 0).

\begin{table}[!htbp]
\centering
\caption{CREMI~A with added Gaussian noise (seed 0). Clean: PSNR against the volume without noise; noisy: against the training data. Noisy input: the training data itself scored against the clean volume. SliceGaussian: complete method; smoothed analysis: one-pixel in-plane smoothing of the volume analysed by Phase~I only, $\tau_q$ = 0.1. Without noise, SliceGaussian reaches 39.05\,dB with 516,896 Gaussians and 3DGS 37.43\,dB (Table~\ref{tab:cremi}). Bold: best clean PSNR for each noise level.}
\label{tab:noise}
\footnotesize
\begin{tabular}{@{}lcccccc@{}}
\toprule
 & \multicolumn{3}{c}{\textbf{Noise std 0.02}} & \multicolumn{3}{c}{\textbf{Noise std 0.05}} \\
\cmidrule(lr){2-4}\cmidrule(lr){5-7}
\textbf{Variant} & \textbf{Clean} & \textbf{Noisy} & \textbf{Gaussians} & \textbf{Clean} & \textbf{Noisy} & \textbf{Gaussians} \\
\midrule
Noisy input & 33.98 & -- & -- & 26.02 & -- & -- \\
SliceGaussian, $\tau_q$ = 0.2 & 35.27 & 31.83 & 179,367 & 32.47 & 26.38 & 681,771 \\
SliceGaussian, $\tau_q$ = 0.1 & \textbf{37.11} & 33.34 & 633,964 & 30.05 & 27.21 & 1,642,481 \\
SliceGaussian, $\tau_q$ = 0.05 & 36.47 & 34.38 & 1,943,978 & 30.39 & 26.45 & 1,999,983 \\
SliceGaussian, smoothed analysis & 37.04 & 33.00 & 442,546 & \textbf{33.11} & 26.21 & 486,644 \\
3DGS~\cite{kerbl2023gaussian} & 36.05 & 32.76 & 1,012,959 & 30.43 & 26.16 & 1,005,192 \\
\bottomrule
\end{tabular}
\end{table}

Noise drives subdivision. At the default threshold the final count grows from 516,896 without noise to 633,964 at noise 0.02 and 1,642,481 at noise 0.05: noise adds high-frequency energy, shortens the estimated wavelength and makes more Gaussians violate it. At $\tau_q$ = 0.05 the count reaches the safety limit of $2 \times 10^{6}$ at the higher noise level.

Fidelity to noisy data is not fidelity to the structure. At noise 0.05 the ranking against the noisy data reverses against the clean volume: among the SliceGaussian variants, the default threshold fits the noisy data best (27.21\,dB) and the clean volume worst (30.05\,dB), whereas $\tau_q$ = 0.2 is 2.42\,dB better against the clean volume with 41\% of the Gaussians. More Gaussians reproduce more of the noise, which PSNR against the noisy data rewards; this is the effect seen on EPFL and SNEMI3D, where only noisy data is available.

Smoothing the analysis keeps the count near the clean one. Smoothing only the volume that Phase~I analyses, without changing the training data or the loss, gives 442,546 and 486,644 Gaussians. At noise 0.02 it is within 0.07\,dB of the default against the clean volume with 70\% of its Gaussians; at noise 0.05 it is the best variant, 3.06\,dB above the default and 2.68\,dB above 3DGS against the clean volume, with less than half the Gaussians of 3DGS. At noise 0.02 the default SliceGaussian is 1.06\,dB above 3DGS against the clean volume with 63\% of its Gaussians. Every fit improves on the noisy input against the clean volume, by 1.3--3.1\,dB at noise 0.02 and 4.0--7.1\,dB at noise 0.05. Here the smoothing scale is fixed; setting it from the estimated noise level would make Phase~I noise-aware.

\subsection{Parameter sensitivity}
\label{sec:sensitivity}
We change one setting of the complete method at a time, on CREMI~A / B / C with seed 0: the largest scale $\sigma_S$ of the scale space, $4$, $8$ and $32\,h_{\min}$ instead of $16\,h_{\min}$ (16, 32 and 128\,nm instead of 64\,nm on CREMI), keeping the smallest scale and the ratio $\sqrt{2}$; the percentile that summarises the ratio over the support of a Gaussian; the threshold $\tau_q$; the weight $\beta_r$; and the largest scale ratio. Table~\ref{tab:sensitivity} gives the results. The runs use the implementation of Sec.~\ref{sec:implementation}; the conference version reported the same settings with the earlier implementation, and the two agree within 0.01\,dB.

\begin{table}[!htbp]
\centering
\caption{Parameter sensitivity of the complete method, one setting changed at a time (CREMI A / B / C, seed 0). Gaussians: final count in thousands. Time: fitting time. ‡: the Phase~I count exceeds the re-estimation limit of $10^{6}$, so the Phase~I population is optimised for three cycles without re-estimation, or a limit on the count was reached. The largest scale ratio (10, 100, 1,000) changes no PSNR by more than 0.01\,dB and is omitted. $\sigma_S$: largest scale of the analysis. Lower part: equal-count control, with re-estimation switched off and the threshold of one population set by bisection to reach the count of the other.}
\label{tab:sensitivity}
\footnotesize
\resizebox{\columnwidth}{!}{%
\begin{tabular}{@{}llccc@{}}
\toprule
\textbf{Setting} & \textbf{Value} & \textbf{PSNR (dB)} & \textbf{Gaussians ($\times 10^{3}$)} & \textbf{Time (s)} \\
\midrule
$\sigma_S$ & 16\,nm\,‡ & 40.91 / 40.06 / 41.69 & 1,219 / 1,532 / 1,311 & 194 / 197 / 195 \\
 & 32\,nm & 39.50 / 37.88 / 40.03 & 645 / 592 / 759 & 144 / 146 / 147 \\
 & 64\,nm (default) & 39.05 / 37.29 / 39.65 & 517 / 472 / 674 & 147 / 146 / 148 \\
 & 128\,nm & 38.92 / 37.14 / 39.59 & 487 / 442 / 662 & 147 / 145 / 147 \\
Percentile & P75 & 38.83 / 36.94 / 39.28 & 468 / 408 / 588 & 145 / 146 / 149 \\
 & P95 & 39.16 / 37.47 / 39.84 & 545 / 510 / 724 & 147 / 144 / 146 \\
 & maximum & 39.35 / 37.78 / 40.16 & 597 / 586 / 820 & 148 / 146 / 152 \\
$\tau_q$ & 0.8 & 32.38 / 31.34 / 30.54 & 85 / 85 / 83 & 141 / 141 / 141 \\
 & 0.4 & 32.42 / 31.40 / 30.71 & 85 / 85 / 85 & 141 / 145 / 144 \\
 & 0.2 & 35.24 / 33.44 / 34.80 & 153 / 131 / 188 & 143 / 145 / 143 \\
 & 0.05\,‡ & 40.89 / 39.59 / 40.22 & 1,654 / 1,791 / 2,000 & 213 / 214 / 212 \\
$\beta_r$ & 0 & 38.89 / 37.27 / 39.54 & 461 / 408 / 578 & 142 / 142 / 144 \\
 & 0.01 & 39.01 / 37.31 / 39.63 & 478 / 428 / 609 & 145 / 145 / 148 \\
 & 1\,‡ & 38.05 / 36.25 / 37.80 & 1,000 / 1,000 / 1,000 & 154 / 154 / 160 \\
\midrule
\multicolumn{5}{@{}l}{\emph{Equal count, no re-estimation}} \\
Count of 16\,nm & $\sigma_S = 16$\,nm & 40.91 / 40.06 / 41.69 & 1,219 / 1,532 / 1,311 & 195 / 195 / 195 \\
 & $\sigma_S = 64$\,nm & 40.56 / 39.31 / 41.07 & 1,219 / 1,532 / 1,311 & 196 / 197 / 197 \\
Default count & $\sigma_S = 16$\,nm & 38.89 / 37.23 / 39.52 & 420 / 359 / 496 & 145 / 143 / 142 \\
 & $\sigma_S = 64$\,nm & 38.78 / 36.94 / 39.22 & 420 / 359 / 496 & 147 / 146 / 146 \\
\bottomrule
\end{tabular}}
\end{table}

The threshold $\tau_q$ moves the method along a trade-off between fidelity and size. Lowering it from 0.2 to 0.1 and 0.05 raises the PSNR from 33.44--35.24 to 37.29--39.65 and 39.59--40.89\,dB, while the count grows from 0.13--0.19 to 0.47--0.67 and 1.65--2.0 million, and the fitting time from 143--148\,s to 212--214\,s; from $\tau_q = 0.4$, almost no candidate is subdivided. The count is thus adapted to the data but not free of settings: $\tau_q$ is a quality setting, like that of a codec, chosen once on CREMI and kept for every volume. The percentile and $\sigma_S$ act mainly through the count, in the same way. $\beta_r = 0$ and 0.01 give slightly fewer Gaussians and change the PSNR by $-$0.16 to +0.02\,dB, whereas $\beta_r = 1$ reaches the re-estimation limit and loses 1.0--1.9\,dB, as in Sec.~\ref{sec:loss}. The largest scale ratio is never active at the values tested.

One exception does not follow the count. With $\sigma_S = 16$\,nm instead of 64\,nm, the complete method reaches 40.91 / 40.06 / 41.69\,dB with 1.22--1.53 million Gaussians, 0.02 / 0.47 / 1.47\,dB above $\tau_q = 0.05$, which has more Gaussians, 1.65--2.0 million. Neither run is the normal method: both exceed the re-estimation limit in Phase~I, so both optimise their Phase~I population for three cycles without re-estimation. With this largest scale, the estimated wavelength is capped at short values and the violation $\widehat{q}$ falls in a narrow band above the threshold (10th to 99th percentile 0.31--0.51 on CREMI~A). Every candidate is then subdivided, 93\% of them four times along the first axis, and the population becomes nearly uniform: oriented and anisotropic, but hardly concentrated by the wavelength.

Because these two runs differ in count as well as in placement, we separated the two with an equal-count control (lower part of Table~\ref{tab:sensitivity}). Re-estimation was switched off in all four runs, so that each population was optimised for three cycles at the size Phase~I gave it, and the threshold of one population was set by bisection to reach the count of the other. At the count of $\sigma_S = 16$\,nm, 1.22--1.53 million, $\sigma_S = 16$\,nm is 0.35 / 0.75 / 0.62\,dB above the default. At the Phase~I count of the default, 0.36--0.50 million, the difference is smaller but has the same sign, 0.11 / 0.29 / 0.30\,dB. These are single runs, but the differences are far larger than the standard deviation over seeds of the complete method, at most 0.013\,dB. The advantage of $\sigma_S = 16$\,nm is therefore not a matter of count: on CREMI, a wavelength estimated from scales up to 16\,nm places the same number of Gaussians better than one estimated from scales up to 64\,nm, and more so at higher counts.

All other results in this paper use $\sigma_S = 64$\,nm. Adopting 16\,nm would not change one setting alone: with the default threshold, it gives more than $10^{6}$ Gaussians, above the re-estimation limit, so the threshold or a target count would have to be chosen again and the comparisons repeated, and the control has been run only on CREMI.

\subsection{Visual comparison of the Phase~I components}
\label{sec:visual}
\begin{figure}[!htbp]
\centering
\includegraphics[width=0.6\textwidth]{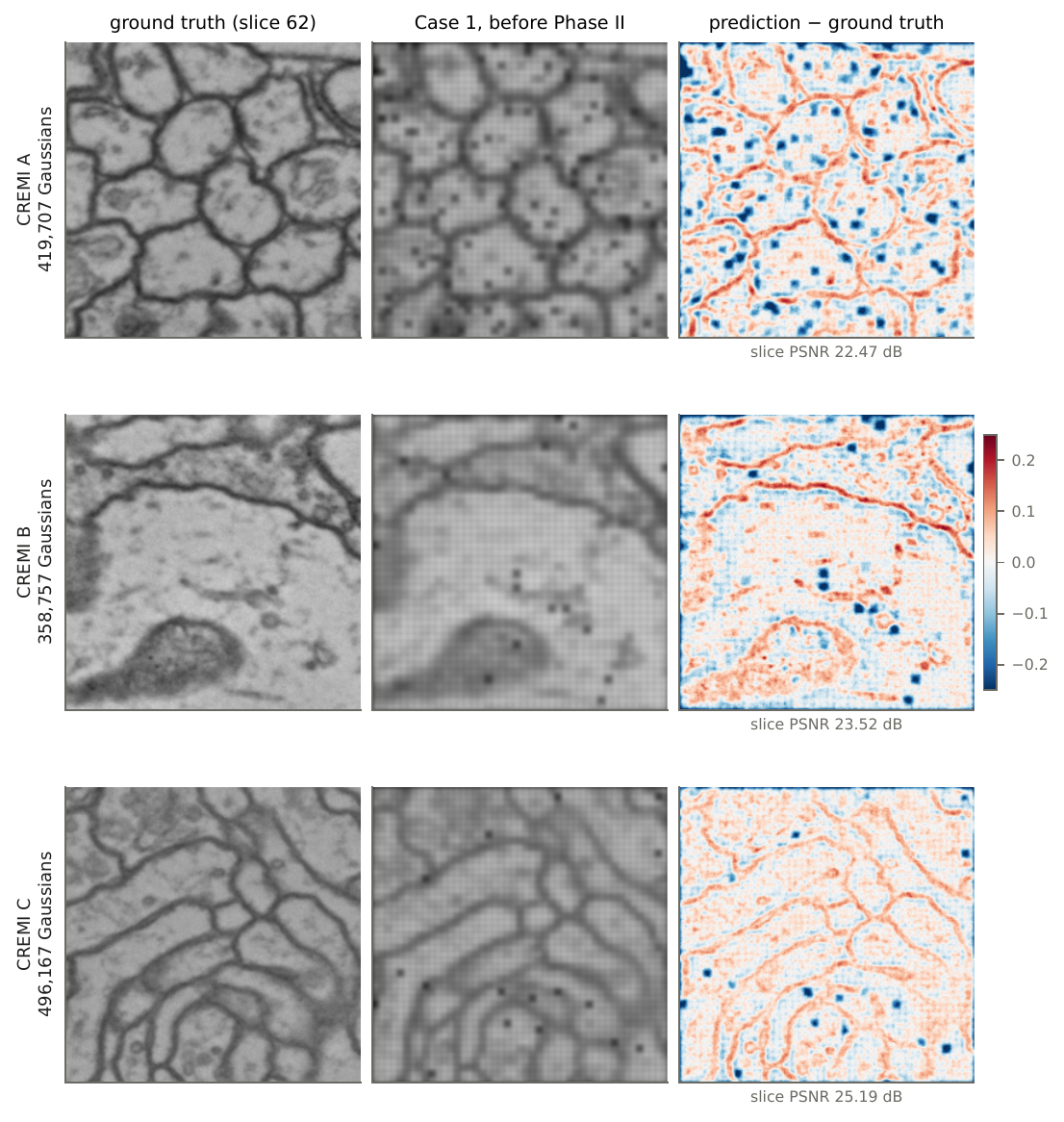}
\caption{Case~1, the uniform grid, on CREMI A, B and C (slice 62): the volume, the population before Phase~II, and their difference ($\pm 0.25$). The PSNR of the slice is given for orientation only.}
\label{fig:case1}
\end{figure}

\begin{figure}[!htbp]
\centering
\includegraphics[width=\textwidth]{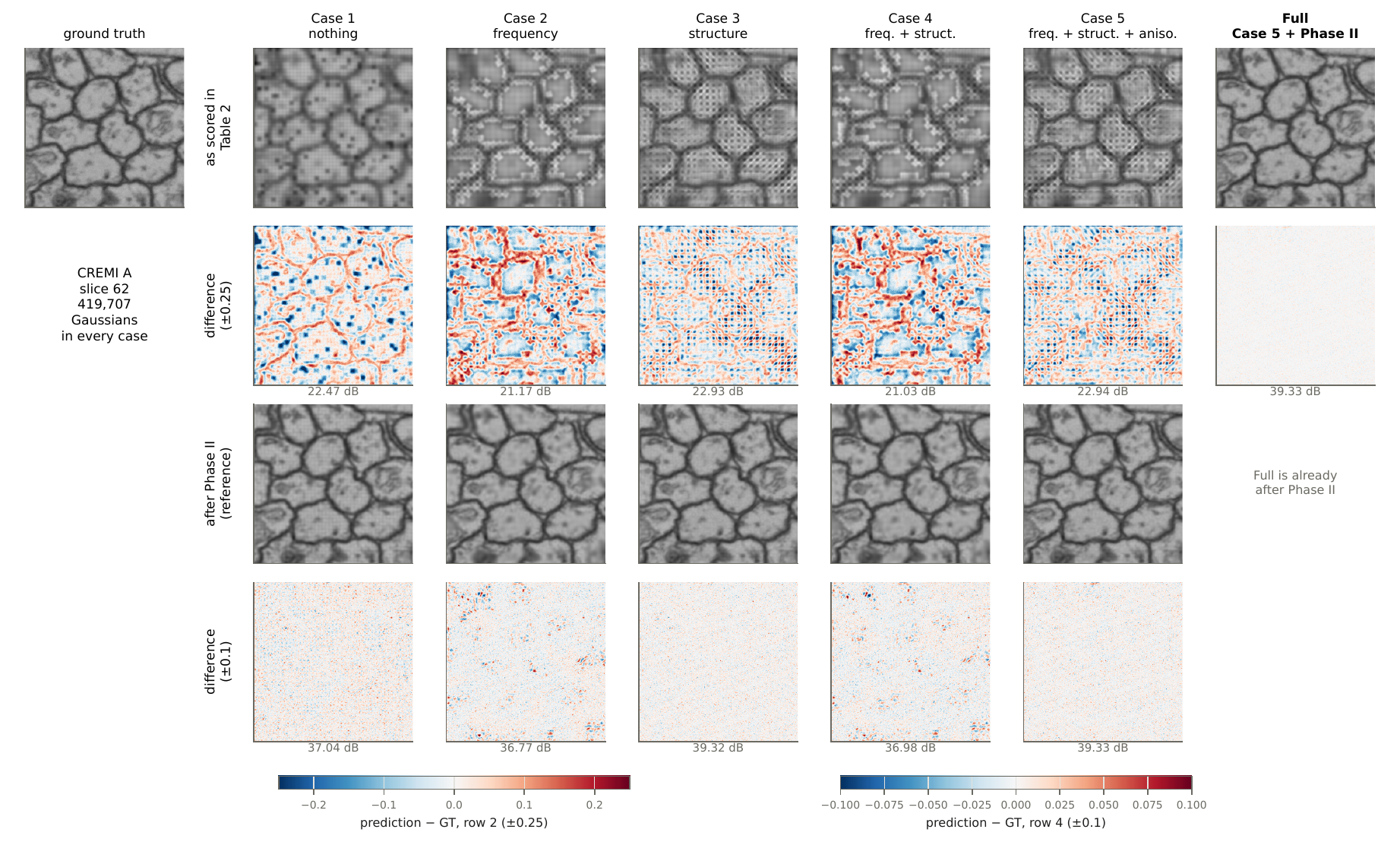}
\caption{All cases of Table~\ref{tab:cases} on slice 62 of CREMI~A, with the same number of Gaussians (``Table~2'' in the panels refers to Table~\ref{tab:cases}). Rows 1--2: each population before Phase~II and its difference from the volume ($\pm 0.25$); last column: Case~5 after Phase~II. Rows 3--4: each population after one Phase~II, and its difference ($\pm 0.1$). Values under the differences: PSNR of the slice, for orientation only.}
\label{fig:cases_a}
\end{figure}

\begin{figure}[!htbp]
\centering
\includegraphics[width=\textwidth]{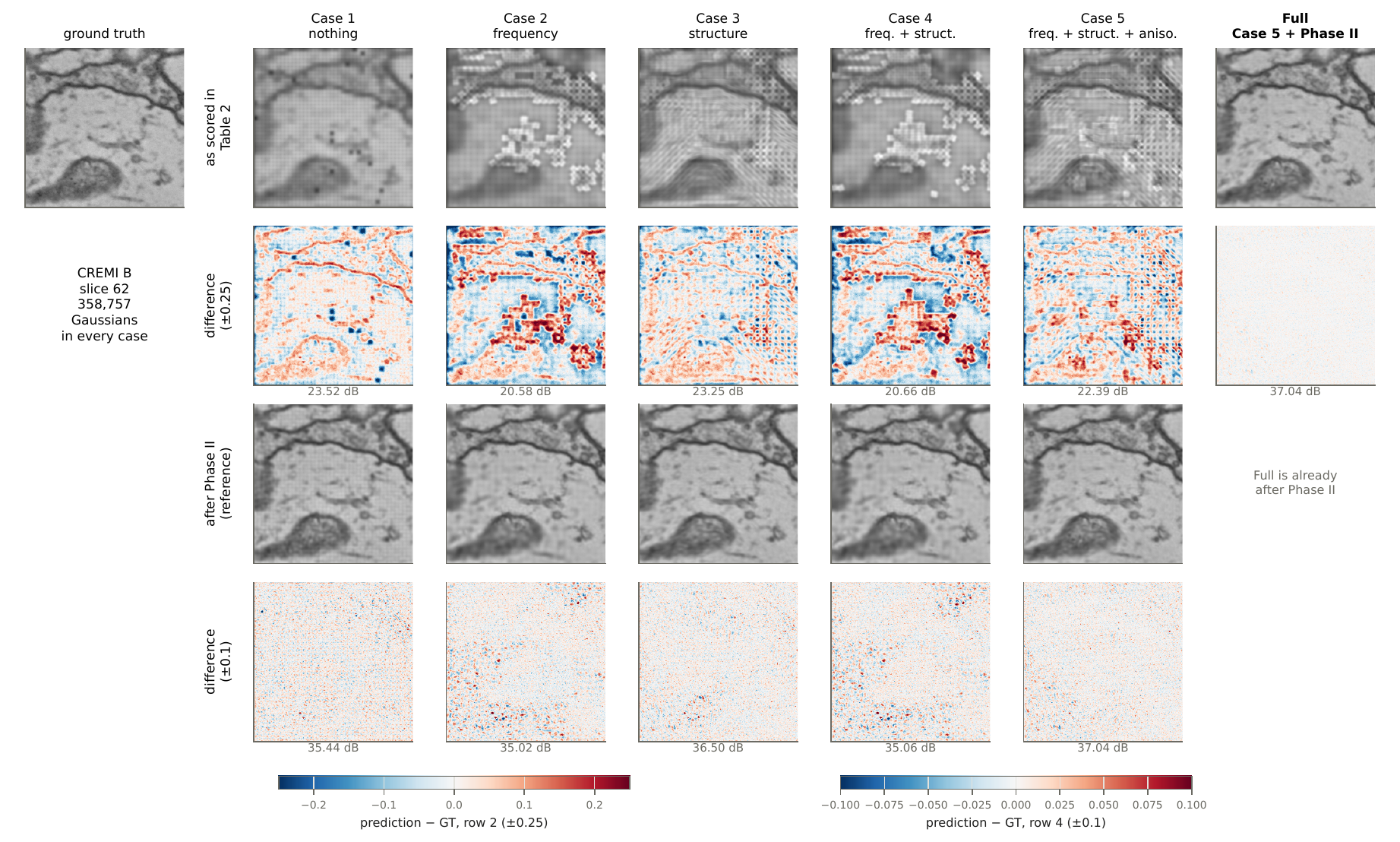}
\caption{All cases on slice 62 of CREMI~B, arranged as in Fig.~\ref{fig:cases_a}.}
\label{fig:cases_b}
\end{figure}

\begin{figure}[!htbp]
\centering
\includegraphics[width=\textwidth]{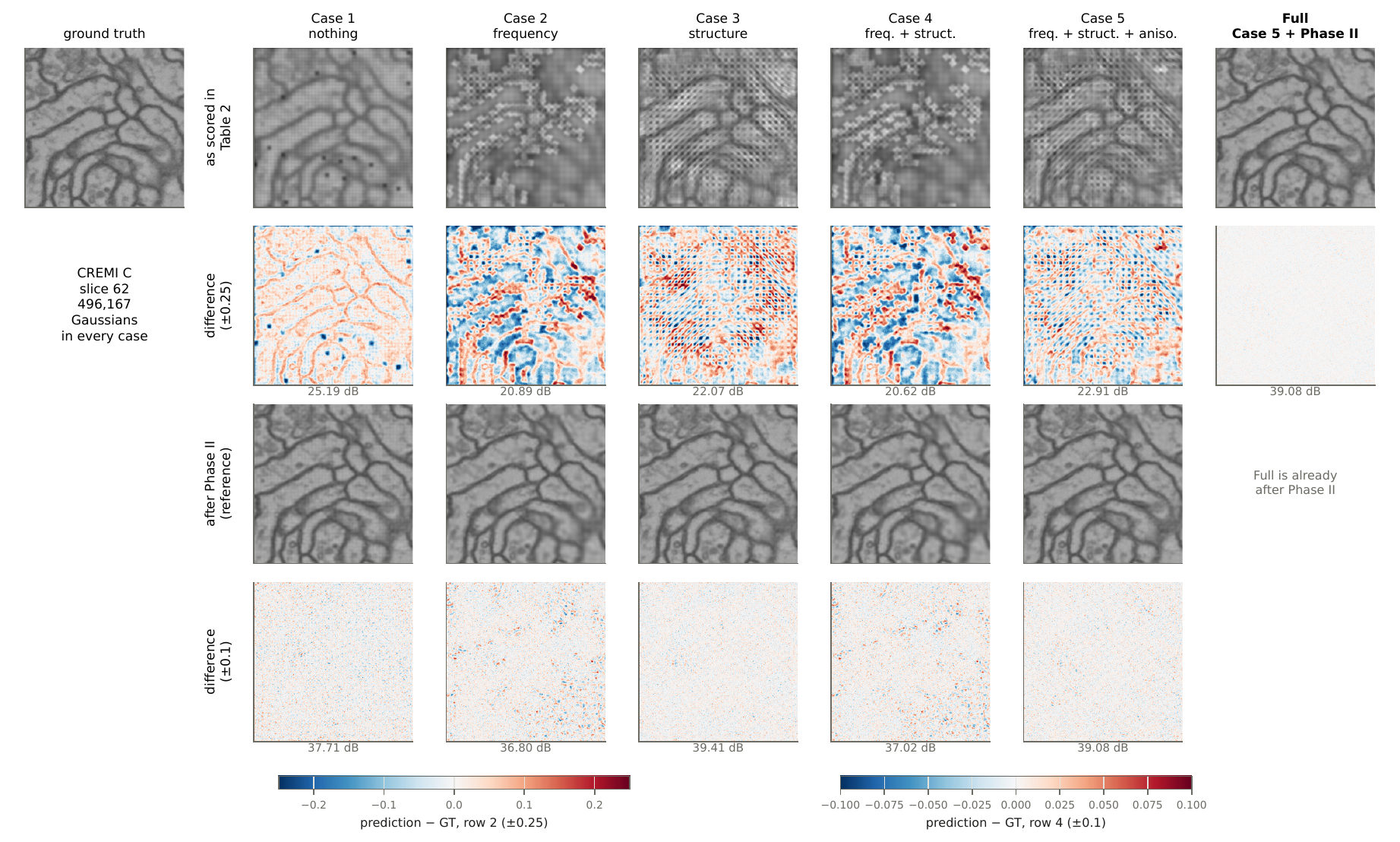}
\caption{All cases on slice 62 of CREMI~C, arranged as in Fig.~\ref{fig:cases_a}.}
\label{fig:cases_c}
\end{figure}

Figs.~\ref{fig:case1}--\ref{fig:cases_c} show the five populations of Table~\ref{tab:cases} on slice 62 of each CREMI volume. Before Phase~II, the uniform grid reproduces each slice as a blurred copy with a visible lattice (Fig.~\ref{fig:case1}); the isotropic populations driven by the wavelength, Cases~2 and~4, appear as blocks of round Gaussians with large block-shaped errors; and the oriented populations, Cases~3 and~5, appear as a fine oriented texture. After Phase~II every population looks close to the volume, and the cases differ in their errors: Cases~2 and~4 keep clustered errors where round Gaussians cannot follow a thin membrane, Case~1 keeps a faint lattice, and the errors of Cases~3 and~5 are fine and evenly spread. A single slice can rank the cases differently from the volume: on slice 62 of CREMI~C, Case~3 scores 39.41\,dB and Case~5 39.08\,dB after Phase~II, whereas over the volume Case~5 is higher, 39.29 against 38.74\,dB.

\section{Discussion}
\subsection{What determines reconstruction quality?}
The CREMI results suggest that the main benefit of SliceGaussian is not simply its final number of primitives, but how that population is oriented and divided. At matched counts, SliceGaussian exceeds the strongest competing Gaussian baseline, SAD-GS, by 1.53--3.23\,dB across the three volumes (Sec.~\ref{sec:capacity}). The component analysis helps explain this difference: structure-guided orientation and per-axis anisotropic subdivision provide most of the gain, while adding wavelength information on top of structure contributes a smaller but consistent 0.14--0.55\,dB (Sec.~\ref{sec:components}). A uniform or isotropic population can therefore spend the same capacity in directions that do not match the local image structure.

The result is consistent with the distinction between SliceGaussian and training-driven densification methods such as 3DGS and SAD-GS~\cite{kerbl2023gaussian,lyu2026sadgs}. Those methods use reconstruction signals during optimisation to decide where to add primitives; Phase~I instead uses the volume's measured frequency and orientation before fitting. The allocation experiments indicate that the benefit is not merely from making splits earlier: when the same splits are applied early during training, the final scores approach those of upfront allocation (Sec.~\ref{sec:allocation}). Rather, estimating an appropriately oriented population is important, and an early, useful initialisation also gives optimisation a strong start. On CREMI, the initial population already reaches 21.5--23.0\,dB, and SliceGaussian reaches 28--30\,dB in 10--13\,s, substantially sooner than GaussianPile in this setup (Sec.~\ref{sec:time}).

Re-estimation serves the setting in which the final population budget is unspecified. Given the user-selected refinement threshold $\tau_q$, it updates the population according to directional scale violations after optimisation; it does not select an optimal count independently of that threshold. The matched-count control without re-estimation finishes 0.18--0.39\,dB above the complete method, while re-estimation temporarily lowers reconstruction quality as children replace their parents (Sec.~\ref{sec:reest}). That control uses the final count from the complete run. The two protocols therefore address different inputs: threshold-driven population adaptation when no count is prescribed, and fixed-count fitting when a budget is available. The complete method remains our default for the former setting; for a specified budget, the fixed-count protocol is preferable in these experiments.

\subsection{The target matters on noisy volumes}
The CREMI advantage does not transfer unchanged to noisier data. Against the measured values, SliceGaussian is below the Gaussian baselines on EPFL CA1 and slightly below SAD-GS on SNEMI3D (Sec.~\ref{sec:neural}). This is not a clean comparison of fidelity to underlying structure: these volumes have no noise-free reference, so a method that reproduces more acquisition noise can score better against the recorded data. On EPFL, the lower estimated noise reproduction by SliceGaussian and its higher score against a one-voxel-smoothed reference are consistent with that explanation, but neither measure establishes which reconstruction is closer to the true structure.

The controlled CREMI noise experiment demonstrates the failure mode more directly. At noise standard deviation 0.05, the default Phase~I count grows from about 0.52 million Gaussians on clean CREMI~A to 1.64 million, because noise is interpreted as fine-scale signal. Smoothing only the volume used for population analysis holds the count near 0.49 million and improves the score against the clean volume by 2.68\,dB over 3DGS, though it does not improve the score against the noisy training data (Sec.~\ref{sec:noise}). These results distinguish two goals: matching every measured fluctuation can favour image-space densification, while recovering a smoother underlying structure may favour a noise-aware population estimate. Because the real noisy volumes lack clean references, this conclusion remains conditional rather than definitive.

\subsection{Limitations and implications}
The frequency estimate relies on local band energies and a single directional summary. Where structures cross, averaging their frequency contributions can make the estimated wavelength too long; the synthetic tests show errors up to 32\% and correspondingly larger requested Gaussians near crossings. Fine noise can also trigger subdivisions in otherwise empty regions. A noise-adaptive analysis scale or an explicit noise model could help address both the inflated population and the sensitivity of the result to the scale-space range and $\tau_q$ (Secs.~\ref{sec:wavelength}, \ref{sec:noise}, and~\ref{sec:sensitivity}).

The 3D analysis does not outperform per-slice analysis on these CREMI crops: at the same population size, the 2D control is 0.09--0.44\,dB better after optimisation (Sec.~\ref{sec:2d3d}). With 40\,nm between sections and 4\,nm within each section, limited axial sampling may explain why assigning primitives to axial detail is less useful here. The paired isotropic EPFL control reverses this ordering: 3D analysis improves PSNR by 0.605\,dB on average at a shared budget of 100,000 Gaussians, with higher SSIM and lower MAE (Sec.~\ref{sec:2d3d}). Thus, axial analysis helps on the tested isotropic crop, while per-slice analysis is preferable on the tested CREMI crops. Tissue, noise and the tested budgets also differ, so these results do not isolate voxel isotropy as the cause; broader matched controls remain necessary.

Finally, the population threshold is a quality--capacity setting, and the number of Gaussians can grow substantially as it is tightened or as noise increases. The rate--distortion comparison measures storage costs among continuous representation methods (Sec.~\ref{sec:rd}); it does not establish an advantage over conventional volume compression. SliceGaussian provides an explicit continuous Gaussian field, with content-guided placement and orientation, that can be optimised and evaluated as a representation. The current evidence is limited to the tested microscopy crops, and the GaussianPile comparison uses a reimplementation that could not be checked against the original code (Sec.~\ref{sec:cremi}); broader volumes and independently verified baselines are important next steps.
\section{Conclusion}
We introduced SliceGaussian, a two-phase method that estimates a Gaussian population from multiscale volumetric frequency and 3D structure before optimisation, then fits that population as an explicit continuous field. Its support-aware, per-axis subdivision makes population placement, orientation, and density reflect the structures in the input rather than relying only on optimisation-time signals. On CREMI A, B, and C, SliceGaussian reaches 39.05, 37.29, and 39.64\,dB with 0.47--0.67 million Gaussians. At matched counts, it exceeds the strongest competing Gaussian baseline, SAD-GS, by 1.53--3.23\,dB on all three volumes. The component experiments identify oriented anisotropic subdivision as the largest contributor, with frequency-aware matching providing a further consistent improvement. In the tested setup, the complete method also reaches practical quality targets substantially sooner than GaussianPile. These results show that estimating a useful population can improve both fidelity and efficiency: the arrangement of the Gaussians matters, not just their number. The method is not a general-purpose volume compressor, and noise can inflate its population when noise is mistaken for fine structure. Future work should make the estimate noise-aware and evaluate it on broader modalities and volumes with better-resolved axial detail.
\section*{Declarations}
\placeholder{Funding, competing interests, author contributions, ethics, data and code availability, as applicable.}

\end{document}